\ifdefined\pdfminorversion\pdfminorversion=7\relax\fi 
\documentclass[11pt]{article}
\usepackage{spavla_arxiv}
\usepackage{xspace,enumitem,adjustbox}
\usepackage[hypertexnames=false]{hyperref}
\newcommand{\EgoTrackStartSupplement}{}
\usepackage{makecell}
\usepackage{multirow}
\usepackage{booktabs}
\usepackage{colortbl}
\usepackage{listings}
\definecolor{rowhl}{RGB}{232,243,250}
\usepackage[T1]{fontenc}

\newcommand{\method}{EgoTrack\xspace}
\newcommand{\infra}{EgoInfra\xspace}
\newcommand{\pretraindata}{EgoTrack-Public\xspace}
\newcommand{\capturedata}{EgoTrack-Capture\xspace}
\newcommand{\R}{\mathbb{R}}
\newcommand{\T}{\mathbf{T}}
\newcommand{\Rot}{\mathbf{R}}
\newcommand{\p}{\mathbf{p}}
\newcommand{\pel}{\mathrm{pel}}
\newcommand{\Log}{\operatorname{Log}}

\newcommand{\eg}{\emph{e.g.}\xspace}
\setlist[itemize]{nosep,leftmargin=*}
\renewcommand{\arraystretch}{1.08}

\headerlogos{\headerlogo{\includegraphics[height=\headerlogoheight]{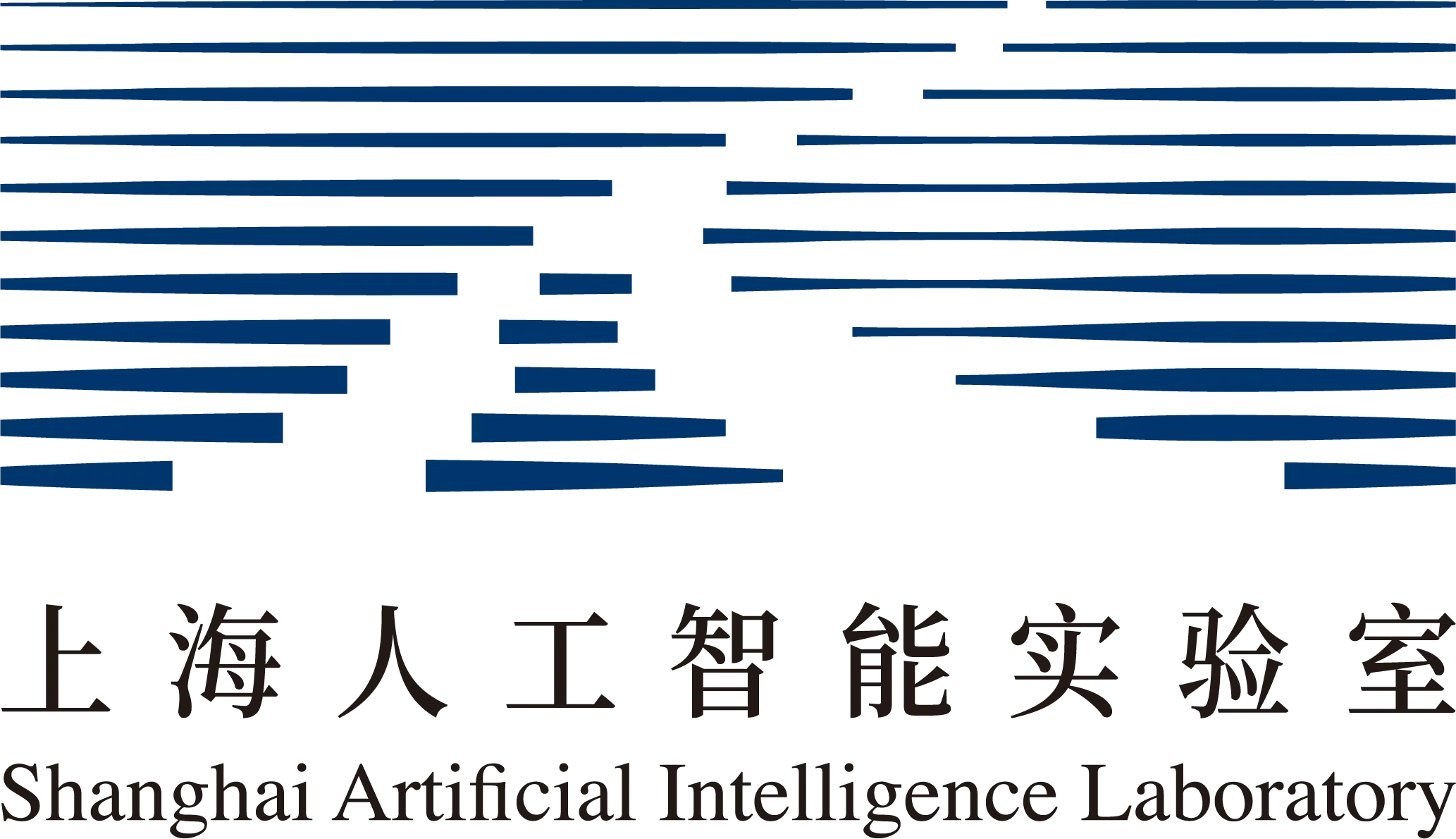}}}{%
  \headerlogo{\includegraphics[height=\headerlogoheight]{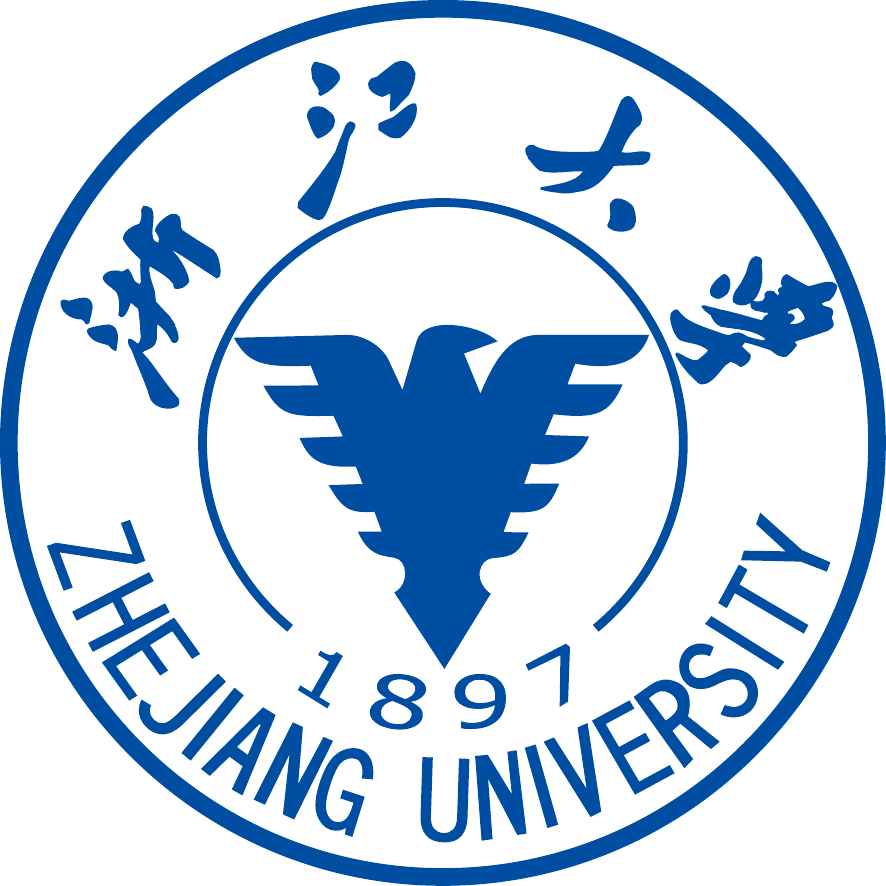}}\hspace{\headerlogogap}%
  \headerlogo{\includegraphics[height=\headerlogoheight]{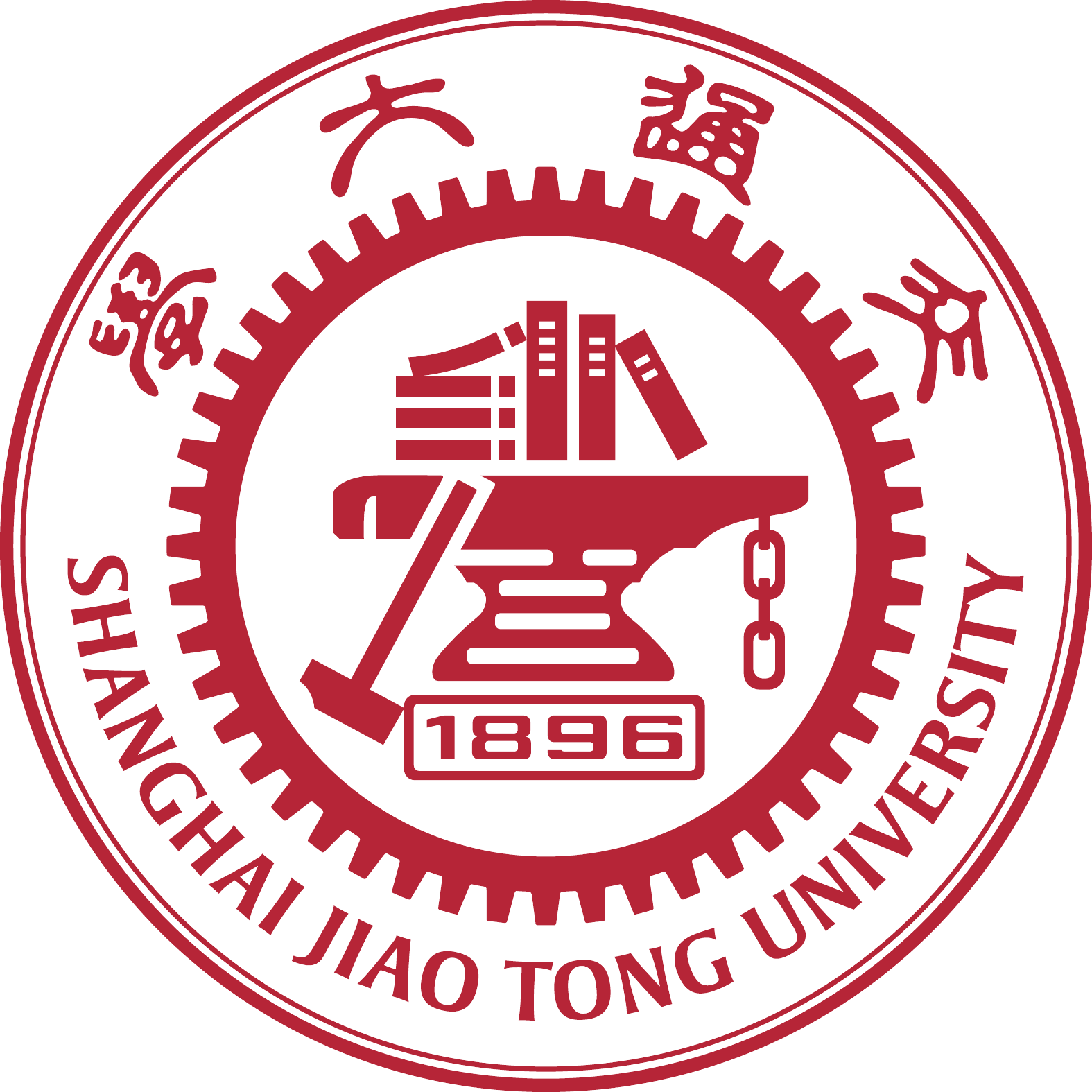}}\hspace{\headerlogogap}%
  \headerlogo{\includegraphics[height=\headerlogoheight]{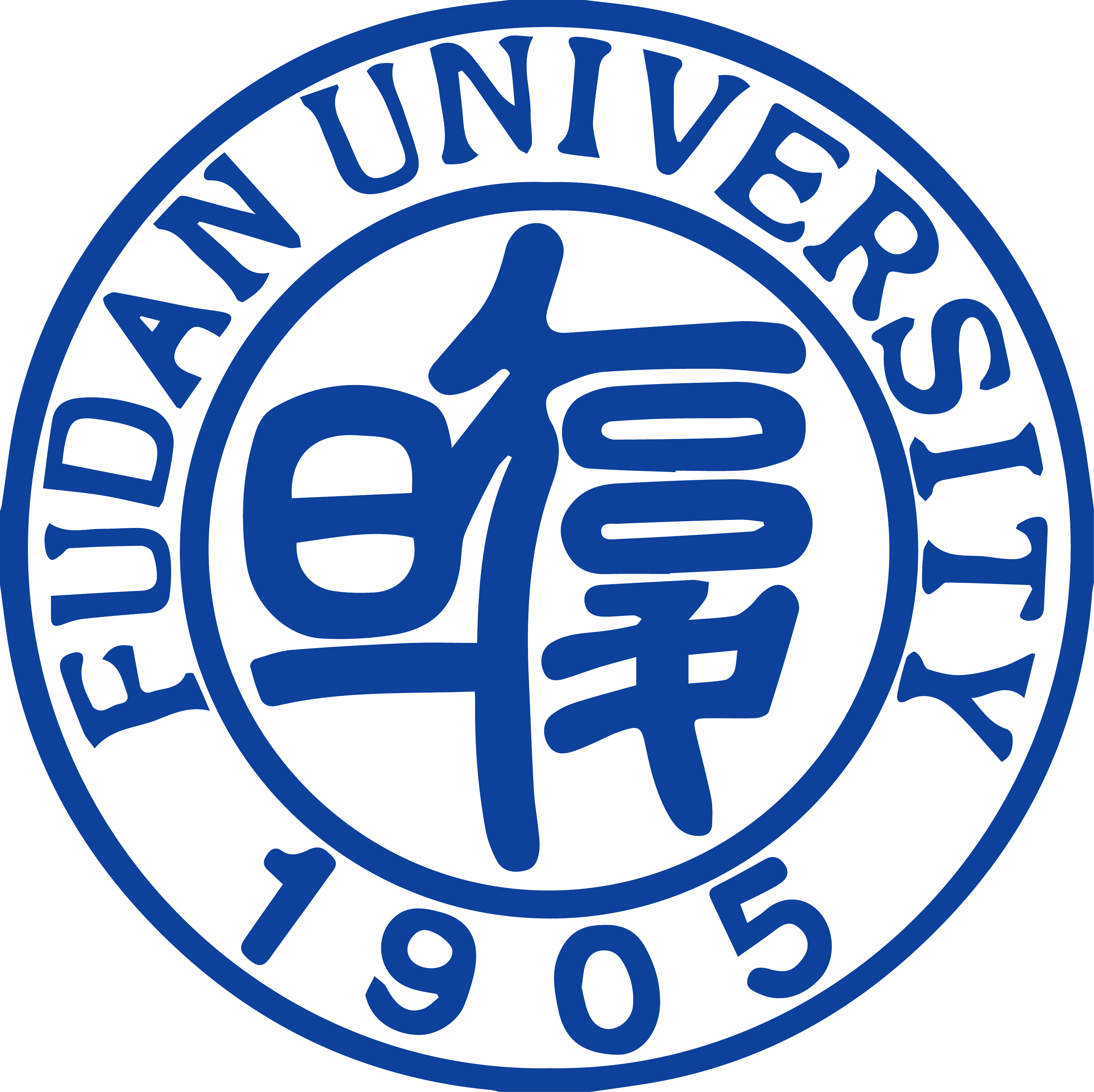}}\hspace{\headerlogogap}%
  \headerlogo{\includegraphics[height=\headerlogoheight]{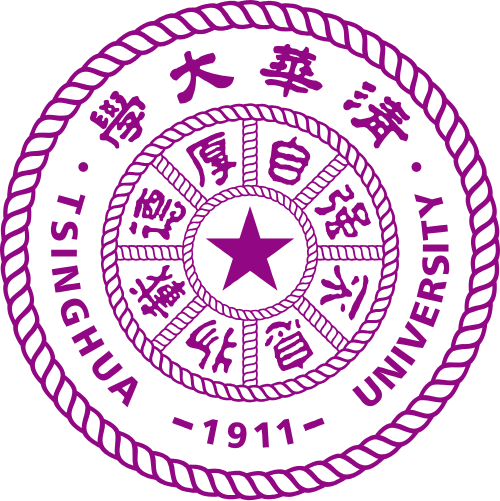}}\hspace{\headerlogogap}%
  \headerlogo{\includegraphics[height=\headerlogoheight]{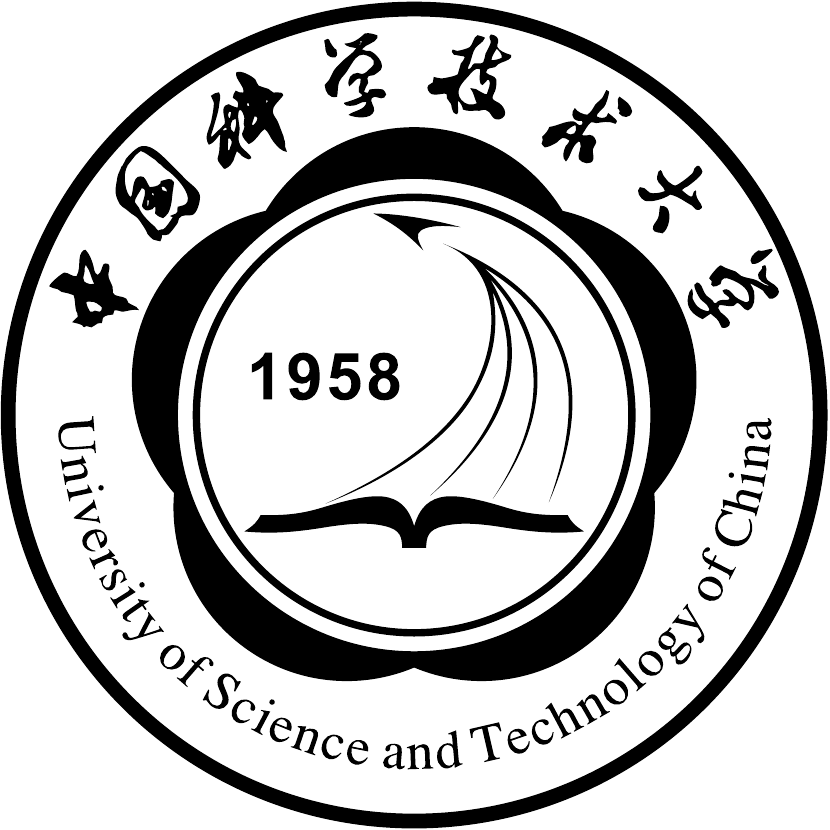}}}
\hypersetup{
  pdftitle={EgoTrack: Learning Humanoid Loco-Manipulation from Human Egocentric Demonstrations},
  pdfsubject={Humanoid loco-manipulation from egocentric human demonstrations},
  pdfauthor={Bin Wang, Zenghao Tang, Pingrui Zhang, ZiRui Wang, Zhangrui Chen,
    Furui Xu, Liangjun Xing, Yufei Xue, Xinyi Chen, Kaixu Chen, Xiaoxu Xu,
    Jingbo Wang, Kailin Li, Weinan Zhang}
}
\title{EgoTrack: Learning Humanoid Loco-Manipulation\\
  from Human Egocentric Demonstrations}
\newcommand{\affilnum}[1]{\textsuperscript{#1}}
\author{%
  \small Bin Wang\affilnum{1,2*}\quad Zenghao Tang\affilnum{2,3*}\quad
  Pingrui Zhang\affilnum{4*}\quad ZiRui Wang\affilnum{1,2*}\quad Zhangrui Chen\affilnum{4*}\\
  \small Furui Xu\affilnum{2,4}\quad Liangjun Xing\affilnum{5}\quad
  Yufei Xue\affilnum{3,2}\quad Xinyi Chen\affilnum{4,2}\quad Kaixu Chen\affilnum{6,2}\\
  \small Xiaoxu Xu\affilnum{2}\quad Jingbo Wang\affilnum{2}\quad
  Kailin Li\affilnum{2\textdagger}\quad Weinan Zhang\affilnum{2,3\textdagger}\\[-2pt]
  \rule{.38\textwidth}{.7pt}\\
  {\footnotesize \affilnum{1}Zhejiang University\quad
   \affilnum{2}Shanghai Artificial Intelligence Laboratory\quad
   \affilnum{3}Shanghai Jiao Tong University}\\[-1pt]
  {\footnotesize \affilnum{4}Fudan University\quad \affilnum{5}Tsinghua University\quad
   \affilnum{6}University of Science and Technology of China}\\[3pt]
  {\footnotesize \affilnum{*}Equal contribution.\quad \affilnum{\textdagger}Corresponding authors.}%
}

\begin{document}
\begin{titlebox}
  \maketitle
  \vspace{-1.6em}
  \tcbline
  \begin{minipage}{\linewidth}
    \centering
    \includegraphics[width=\linewidth]{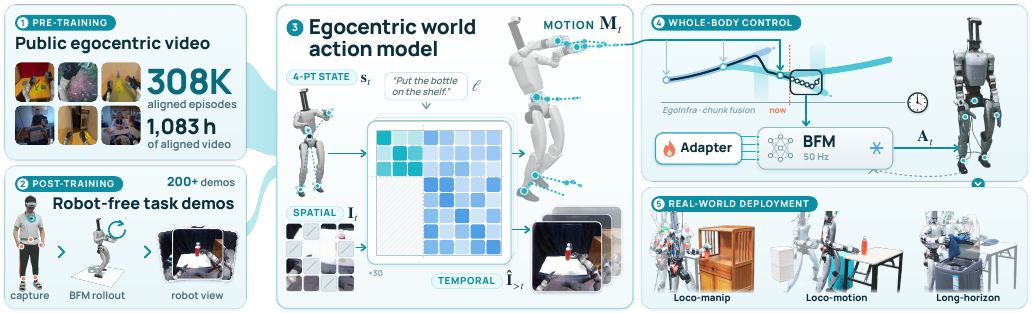}
    \captionsetup{hypcap=false}
    \captionof{figure}{\textbf{EgoTrack overview.}
    We pretrain a world action model on public egocentric video and adapt it using human demonstrations replayed in simulation and a few teleoperated episodes. At deployment, \infra converts the model's motion predictions into continuous 50\,Hz references for the Behavior Foundation Model (BFM), which controls the 29-DoF Unitree G1.}
    \label{fig:teaser}
  \end{minipage}
\end{titlebox}

\begin{abstract}
We present \method, a two-stage framework for learning humanoid loco-manipulation from egocentric human demonstrations with limited teleoperation.
A shared whole-body action space connects public videos, task demonstrations recorded without a robot, and teleoperated episodes.
In public videos, we preserve the recorded viewpoint and replace the demonstrator's arms with robot arms that follow the retargeted motion.
We use the resulting 308K rendered episodes to pretrain a 6B-parameter world action model that jointly predicts future video and motion.
When a humanoid follows a demonstration, tracking errors can shift both its hands and its viewpoint.
For task adaptation, we replay the retargeted motion through the deployment controller in simulation and correct wrist and pelvis commands with iterative learning control.
We pair the corrected commands with simulated body states and images reconstructed from the head-camera poses of the same rollout.
We adapt the model on these examples and a few teleoperated demonstrations.
\infra connects capture, alignment, training, and closed-loop deployment through a common episode format.
We evaluate a Unitree G1 on three real-world tasks, giving partial credit for completing intermediate stages.
With the same teleoperation budget, \method achieves a mean process success rate of 63.2\%, compared with 32.9\% for teleoperation alone.
Our code and demo are coming soon.
\end{abstract}

\clearpage
\section{Introduction}
\label{sec:intro}

Consider a humanoid walking up to a table to grab a bottle. On the final step, a slight shift in torso pitch moves the bottle across the camera view while a lagging hand closes short of the grasp. Teleoperation pairs commands with the images and body states the robot experiences~\cite{he2024omnih2o,fu2024humanplus,ze2025twist,ben2025homie}, but collecting it per task is costly. How can egocentric human demonstrations reduce teleoperation for humanoid loco-manipulation?

Public egocentric datasets cover diverse daily activities~\cite{grauman2022ego4d,hoque2025egodex,ma2024nymeria}, supporting policy pretraining~\cite{yang2025egovla,zheng2026egoscale,lambdahumanoid2026lambda0} and whole-body skill learning~\cite{chen2026egohumanoidv2,zhou2026koda}. Data sources require different alignment because public videos can lack ground geometry or leg tracking yet support kinematic pretraining. Even when task recordings capture full-body motion, balancing can shift both the robot hand and camera off the intended trajectory.

We introduce \method, a two-stage framework linking public videos, task captures, and teleoperation through a shared whole-body action space (Fig.~\ref{fig:pipeline}). Pretraining preserves the recorded view and aligns a virtual robot to it, while task adaptation reconstructs the robot view from simulated execution. Our action space encodes pelvis-relative increments of the pelvis, palms, and ankles for a pretrained whole-body controller, the Behavior Foundation Model (BFM)~\cite{zeng2025behavior,zeng2026scaling}. During adaptation, we add two grip commands separate from the BFM input. \infra connects every stage from human demonstration capture through motion alignment and policy training to humanoid robot deployment.

\paragraph{Pretrain.}
From EgoDex~\cite{hoque2025egodex} and Nymeria~\cite{ma2024nymeria}, we retarget human motions and render robot arms into original views. The resulting \pretraindata corpus contains 308K rendered episodes totaling 1,083\,h across two hand embodiments. On \pretraindata, we pretrain a 6B-parameter world action model that jointly predicts future video and motion~\cite{yuan2026fastwam,wan2025}.

\paragraph{Post-train.}
Demonstrators record robot-free task executions with a wearable camera and trackers. We replay retargeted motion through the deployment BFM in simulation, correcting commands with iterative learning control. Reconstructing robot views along this trajectory pairs corrected commands, body states, and views from one rollout. We adapt the model on these examples and a few teleoperated demonstrations.

\paragraph{Real-world evaluation.}
Across three tasks on a Unitree G1, \method with five teleoperated demonstrations per task reaches 63.2\% mean process success, compared with 32.9\% for same-budget teleoperation alone, and achieves 14/36 full completions versus 3/36. Policies trained on 80 teleoperated demonstrations per task attain 44.1\% process success (Table~\ref{tab:main}). Holding downstream data fixed, pretraining on \pretraindata raises process success by 16.5 percentage points (Table~\ref{tab:ablation}).

We make three contributions.
\begin{itemize}[leftmargin=*,itemsep=2pt,topsep=2pt]
    \item Our \textbf{BFM-native whole-body action space} supplies common motion labels across public egocentric video, human task demonstrations, and humanoid robot teleoperation.
    \item Our \textbf{egocentric world action model} predicts video and motion jointly, while a separate execution layer turns asynchronous predictions into continuous BFM references.
    \item Our infrastructure \textbf{\infra} establishes a common episode format so every pipeline stage processes captured demonstrations, teleoperation, and policy rollouts consistently.
\end{itemize}

\section{Related Work}
\label{sec:related}

\paragraph{Cross-embodiment learning from egocentric human data.}
Human video supports high-level planning in a learned latent space~\cite{wang2023mimicplay}, human--robot co-training~\cite{kareer2024egomimic}, and large-scale pretraining of vision-language-action models~\cite{yang2025egovla,luo2025beingh0,zheng2026egoscale}. Public datasets broaden the range of activities and scenes available for training~\cite{grauman2022ego4d,hoque2025egodex,ma2024nymeria}. Phantom~\cite{lepert2025phantom} and Masquerade~\cite{lepert2025masquerade} replace human arms with rendered robot arms and fill in the exposed background.

For humanoids, moving the body also moves the head camera. EgoHumanoid~\cite{shi2026egohumanoid} trains on aligned human and robot data for loco-manipulation, and EgoHumanoid-V2~\cite{chen2026egohumanoidv2} transfers coordinated whole-body skills. The $\lambda_0$ model~\cite{lambdahumanoid2026lambda0} combines egocentric pretraining, robot-aligned whole-body mid-training, and robot post-training.

Methods differ in which images they pair with robot states. EgoAlign~\cite{jiang2026egoalign} retains the recorded human images while refining commands with the controller and recovering robot states through causal replay. KODA~\cite{zhou2026koda} synthesizes robot views from a canonical trajectory and reuses them when regenerating controller-specific labels.

In \method, the deployment controller determines the training viewpoint during task adaptation. We reconstruct images from the head-camera poses reached in simulation and pair them with the corrected commands and body states from the same rollout. A shared pelvis-relative motion representation links these examples to the public videos used for pretraining.

\paragraph{World action models and whole-body control.}
A video model can plan future observations for an inverse dynamics model~\cite{du2023unipi}, learn predictive representations for visuomotor policies~\cite{wu2023gr1,cheang2024gr2,hu2024vpp}, or predict video and actions jointly~\cite{li2025uva,zhu2025uwm}. \method adopts the shared-attention dual-expert architecture of Fast-WAM~\cite{yuan2026fastwam} and retains one video denoising step at inference to condition motion prediction.

Whole-body controllers trained with reinforcement learning support motion tracking and teleoperation~\cite{he2024omnih2o,ze2025twist,luo2025sonic}. Sparse trackers can follow targets for a subset of body points~\cite{tessler2024maskedmimic,he2024hover}. BFM~\cite{zeng2025behavior} and ScaleBFM~\cite{zeng2026scaling} learn to track motion across multiple control modes. Our policy predicts motion increments for five body points in the current pelvis frame, making them invariant to the choice of world origin and heading. At deployment, \infra integrates these increments into world-frame targets for ScaleBFM with gated adapters, so no separate inverse dynamics model is needed. It anchors torso tilt and foot contact to limit drift between successive motion predictions.

\section{\method}
\label{sec:method}

We first define the BFM-native action space, then describe the two human-data pipelines, the egocentric world action model, and their integration through \infra for data collection and closed-loop execution (Fig.~\ref{fig:teaser}).

\subsection{A BFM-Native Whole-Body Action Space}
\label{sec:method_action}

\paragraph{Whole-body controller.}
We use a 29-DoF Unitree G1 controlled by ScaleBFM~\cite{zeng2026scaling,zeng2025behavior}, a pretrained Behavior Foundation Model (BFM): a transformer trained with reinforcement learning in simulation to track sparse body targets while keeping the robot balanced. In its five-point mode, the BFM receives world-frame $\mathbb{SE}(3)$ targets for the pelvis, both wrists, and both ankles at six look-ahead slots, together with a proprioceptive history, and outputs PD joint targets $\mathbf{A}_t \in \R^{29}$ at 50\,Hz. Its released weights stay frozen; we fine-tune only lightweight gated adapters inside its transformer blocks with reinforcement learning in simulation, and their gates start at zero so that training begins from the original BFM.

\paragraph{Pelvis-relative motion parameterization.}
Let $\mathcal{K}=(\pel,\mathrm{lp},\mathrm{rp},\mathrm{la},\mathrm{ra})$ denote the pelvis, two palms, and two ankles, with world poses $\T^j_t=(\Rot^j_t,\p^j_t)\in\mathbb{SE}(3)$ at step $t$, where $\Rot^j_t$ and $\p^j_t$ denote rotation and translation. Each palm is a grasp control point rigidly attached to its wrist, so palm targets map to the BFM's wrist targets through a fixed transform. We express each step's motion as increments in the current pelvis frame:
\begin{equation}
\begin{aligned}
\Delta\p^j_t &= \Rot^{\pel\top}_t\big(\p^j_{t+1}-\p^j_t\big),\\
\Delta\boldsymbol{\phi}^j_t &= \Log\!\big(\Rot^{\pel\top}_t\,\Rot^j_{t+1}\Rot^{j\top}_t\,\Rot^{\pel}_t\big),
\end{aligned}
\label{eq:action}
\end{equation}
where $\Log:\mathbb{SO}(3)\to\R^3$ returns an axis--angle vector, and the conjugation expresses the incremental rotation in the pelvis frame. Stacking $(\Delta\p^j_t,\Delta\boldsymbol{\phi}^j_t)\in\R^6$ over the five keypoints yields the policy's motion command $\mathbf{m}_t\in\R^{30}$ for pretraining; appending two grip commands $g^{\mathrm{L}}_t,g^{\mathrm{R}}_t\in[0,1]$ during task adaptation gives $\mathbf{m}_t\in\R^{32}$. This representation has three properties: (i) every component is measurable from human motion capture and robot forward kinematics, so human and robot data share labels; (ii) pelvis-frame increments are invariant to world origin and heading; and (iii) feasibility and balance are left to the BFM, so no planner or inverse-dynamics model is needed at deployment. During task adaptation and deployment, the policy predicts chunks $\mathbf{M}_t=(\mathbf{m}_t,\dots,\mathbf{m}_{t+H-1})$ of $H{=}40$ steps (0.8\,s at the BFM's 50\,Hz), on the same clock as the camera frames that condition them.

\subsection{Cross-Embodiment Human-Data Pipelines}
\label{sec:method_data}

\begin{figure}[htbp]
    \centering
    \includegraphics[width=\textwidth]{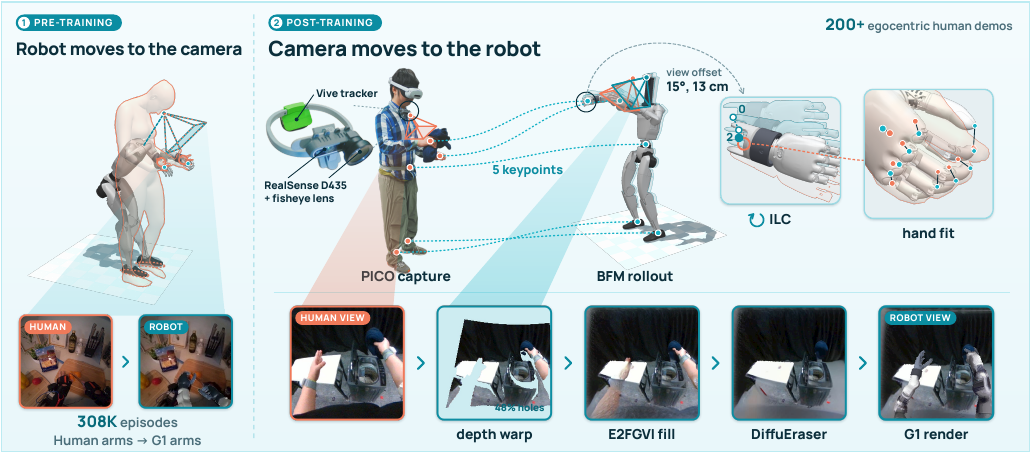}
    \caption{\textbf{Human-data pipelines.} (1)~Public data keep the recorded viewpoint, and the human arms are replaced by kinematically retargeted G1 arms. (2)~Task data pair ILC-compensated commands with simulated BFM states and views reconstructed along the executed head-camera trajectory; the whole G1 is rendered.}
    \label{fig:pipeline}
\end{figure}

Both pipelines (Fig.~\ref{fig:pipeline}) produce the same episode format: egocentric frames $\mathbf{I}_t$ that show the robot, the body state $\mathbf{s}_t$ (Sec.~\ref{sec:method_model}), the motion command $\mathbf{m}_t$, and a language instruction $\ell$.

\paragraph{Pretraining data pipeline.}
\label{sec:method_public}
Public egocentric clips may lack scene geometry or leg tracking and may contain rapid head turns that are difficult for the G1 to follow. For scalable pretraining, we use a kinematic pipeline that preserves the recorded viewpoint and derives motion supervision from retargeted human trajectories without closed-loop BFM replay. EgoDex~\cite{hoque2025egodex} (Apple Vision Pro with ARKit tracking) and Nymeria~\cite{ma2024nymeria} (Aria glasses with Xsens motion capture) are converted in four steps.
(i)~\textbf{Camera-anchored base alignment.} Instead of warping the image, we move the robot to the camera: a virtual head camera on the G1 torso is placed at the recorded camera pose, and the pelvis pose is derived from it through the fixed head-camera mount, so the recorded pixels become the robot's own view. The mount pitch is chosen per clip to keep both hands reachable for as long as possible, and windows with fast head turns are excluded from motion supervision because the robot has no neck.
(ii)~\textbf{Constrained trajectory retargeting.} Human palm targets are transferred at metric scale in the camera frame; for Nymeria, each tracked 3D wrist position is moved onto the camera ray through its detected 2D location~\cite{jiang2023rtmpose}. An inverse-kinematics prior~\cite{zakka2024mink,araujo2025gmr} initializes a 50\,Hz sequential quadratic program tracking both arms under kinematic and self-collision constraints. Palm targets are never edited to fit the robot; motion entries associated with infeasible targets are masked from the action loss.
(iii)~\textbf{Foothold planning.} For Nymeria, each ankle is frozen at touchdown on a pseudo-ground 0.70\,m below the pelvis, footholds the robot cannot reach are moved beneath the hip on the same side, and leg inverse kinematics then solves the leg joints. EgoDex records no legs, so its feet keep a standing stance; lower-body motion supervision is masked in half of the EgoDex training windows.
(iv)~\textbf{Depth-ordered arm compositing.} Only the wearer's arms are replaced. They are segmented by SAM~3.1~\cite{carion2025sam3} and SAM~2.1~\cite{ravi2024sam2} with CoTracker3~\cite{karaev2024cotracker3} prompts, and G1 arms rendered in MuJoCo~\cite{todorov2012mujoco} with the source camera calibration are composited in their place; E2FGVI~\cite{li2022e2fgvi} fills the pixels that the thinner robot arm leaves uncovered. Depth Anything~3~\cite{lin2025depth3} keeps held objects in front of the robot hand, and each clip is rendered with two hand embodiments (Dex3 and Revo1).
Task and subtask instructions are generated by Qwen3.5~\cite{qwen2026qwen35} from the frames and source text, and a second query drops windows likely to contain a severe error. After this check and gates on palm tracking, constraints, and arm visibility, \pretraindata contains 308K rendered episodes and 1,083\,h of video.

\paragraph{Post-training data pipeline.}
\label{sec:method_capture}
Post-training uses task demonstrations recorded without a robot. When the BFM executes this motion in closed loop, the robot's wrists, pelvis, and head camera do not end up where the human's were. Kinematic labels would then supervise motion the robot never performs, and the frames would show a viewpoint the robot never sees. We therefore pair ILC-compensated commands with states from their simulated BFM execution and reconstruct views along the executed head-camera trajectory:
(i)~\textbf{Capture.} The demonstrator wears a PICO headset with five motion trackers (waist, wrists, and ankles) and 26-joint hand tracking. A chest-mounted replica of the robot's head-camera unit is calibrated to the trackers, and recordings share the episode format and clock of teleoperation (Sec.~\ref{sec:method_infra}). Tracked hands are aligned to detected keypoints~\cite{jiang2023rtmpose}, and the wrist target is a weighted Kabsch fit of robot palm, finger roots, and fingertips onto the human joints. A hold starts when the hand closes on a SAM~3.1 object region that then moves with the palm.
(ii)~\textbf{BFM rollout.} We replay the targets through the BFM in MuJoCo, applying three ILC updates to the wrist and pelvis commands. For each segment, we retain the iterate with the lowest position score (Sec.~\ref{sec:exp_alignment}). The compensated command $\mathbf{m}_t$ and the simulated robot state $\mathbf{s}_t$ form the training pair, and the feet follow the executed motion. This mirrors teleoperation, where the policy predicts the operator's command given the robot state actually reached.
(iii)~\textbf{View reconstruction.} The rollout's head camera differs from the human camera, so each frame is warped into it using temporally stabilized metric depth, E2FGVI fills the newly exposed regions, and DiffuEraser~\cite{li2025diffueraser} replaces the wearer. The whole G1 is rendered at the rollout joints with the deployed Revo1 hand.
The compensated commands, simulated states, and reconstructed views thus describe the same execution. The result, \capturedata, contains 274 episodes (2.0\,h) over three tasks with one instruction per task, and is mixed with a few teleoperated episodes for task adaptation.

\subsection{Egocentric World Action Model}
\label{sec:method_model}

Visually guided whole-body loco-manipulation needs two kinds of image knowledge: \emph{temporal}, how scene and body evolve, and \emph{spatial}, where hands and objects are. The policy learns the first by predicting future robot-view video with motion, and the second by masked image reconstruction.

\paragraph{Temporal modeling with a world action model.}
The policy couples a 5B video expert and a 1B action expert that share attention in every layer (6B in total), a dual-expert Mixture-of-Transformers design~\cite{yuan2026fastwam}. Given the current $224{\times}224$ head-camera frame $\mathbf{I}_t$ (encoded by the frozen Wan VAE~\cite{wan2025}), the instruction $\ell$ (encoded by frozen umT5~\cite{chung2023unimax}), and the state $\mathbf{s}_t$, the model denoises future robot-view video latents together with the motion chunk $\mathbf{M}_t$ (eight frames and 40 motion steps during task adaptation). Motion tokens attend to themselves and to a conditioning copy of the video tokens, whereas video tokens never attend to motion, so the motion is inferred from the predicted future (Fig.~\ref{fig:teaser}). During training the copy is the clean target video, noised with probability 0.5; at inference the video is denoised and cached first, then the motion is denoised on it. Both streams use flow matching~\cite{lipman2022flow}:
\begin{equation}
\mathcal{L}=\mathcal{L}_{\mathrm{video}}+\mathcal{L}_{\mathrm{action}}+\lambda_{\mathrm{sp}}\,\mathcal{L}_{\mathrm{spatial}},
\label{eq:loss}
\end{equation}
where invalid motion entries (\eg masked retargeting entries or EgoDex lower-body motion) receive neither noise nor loss.

\paragraph{Spatial modeling with masked reconstruction.}
At 0.8 to 3.2\,s horizons the video loss is dominated by global camera motion, whereas manipulation depends on small hand and object regions. Following masked autoencoders~\cite{he2022mae}, $\mathcal{L}_{\mathrm{spatial}}$ reconstructs masked image regions: one to three frames per window are masked in pixel space before the VAE, and a light head on the video expert regresses their clean latents with weight $\lambda_{\mathrm{sp}}{=}0.1$. During pretraining, each selected frame is masked inside the SAM hand and object regions with probability 0.75 and outside them otherwise, with half of the $32{\times}32$-pixel patches of the chosen region grayed out; task adaptation grays out 20\% of all patches at random, as teleoperated episodes lack such regions.

\paragraph{Four-point state.}
The state $\mathbf{s}_t\in\R^{36}$ describes the two palms and two ankles in the current pelvis frame: for each point, the relative position $\Rot^{\pel\top}_t(\p^j_t-\p^{\pel}_t)$ and the first two columns of $\Rot^{\pel\top}_t\Rot^j_t$, giving $4{\times}(3+6)=36$ dimensions. It is computed in the same way from robot forward kinematics, the simulated rollout, and retargeted human kinematics. It is linearly projected to a single token appended to the text context, so both experts read it through cross-attention. Human-derived and robot states differ in distribution, so pretraining drops the state token with probability 0.3, and task adaptation adds Gaussian noise ($\sigma{=}0.1$ in normalized units) to 30\% of the samples, exposing the policy to both state distributions.

\paragraph{Initialization and training.}
The 5B video expert is initialized from the Wan2.2-TI2V-5B diffusion transformer~\cite{wan2025}, and the narrower 30-layer action expert from a channel-wise interpolation of the same weights. Stage~1 pretrains on \pretraindata for 80K steps with 3.2\,s windows. Stage~2 adapts this pretrained model for 12K steps on the 0.8\,s windows of \capturedata mixed with teleoperation, with camera roll up to $\pm6^\circ$ and mild color jitter.

\subsection{Closed-Loop Execution and \infra}
\label{sec:method_exec}

\paragraph{Execution layer.}
The policy returns chunks asynchronously, while the BFM needs absolute world-frame references at 50\,Hz, so an execution layer integrates each chunk $\mathbf{M}_t$ into a reference trajectory read at the BFM's rate. Each chunk starts from the preceding chunk's predicted keypoint poses at the new observation time. Starting from the measured pose instead would make the commanded tilt follow the robot's lean, and starting from the target being executed would mix overlapping predictions. To limit reference drift, each chunk's start is pulled toward the training data's torso tilt and toward floor contact.

\paragraph{\infra.}
\label{sec:method_infra}
\infra ties all stages together with one episode format and one clock. Teleoperation, human capture, and policy rollouts are stored in the same HDF5 layout (five-point reference window, egocentric images, grip signals, and per-tick timing), and every stream is timestamped on the host's monotonic clock. Teleoperated robot episodes are recorded through the BFM and converted to LeRobot~\cite{cadene2024lerobot} datasets. At deployment, one RTX~4090 workstation runs the compiled policy server and the control stack (input service, TensorRT BFM~\cite{nvidiatensorrt}, VIVE localization, and a 200\,Hz joint bridge) as isolated processes, separating logging and network I/O from the BFM control loop.

\section{Experiments}
\label{sec:experiments}

We organize our evaluation around four questions:
\textbf{(Q1)} How well does \method learn real-world humanoid tasks with limited teleoperation?
\textbf{(Q2)} Does pretraining on converted public demonstrations improve downstream task learning?
\textbf{(Q3)} How accurately does the conversion pipeline align demonstrations with robot execution?
\textbf{(Q4)} Can the conversion pipeline supply usable post-training data at a high retention rate?

\subsection{Experimental Setup}
\label{sec:exp_setup}

\begin{figure}[htbp]
    \centering
    \includegraphics[width=0.9\textwidth]{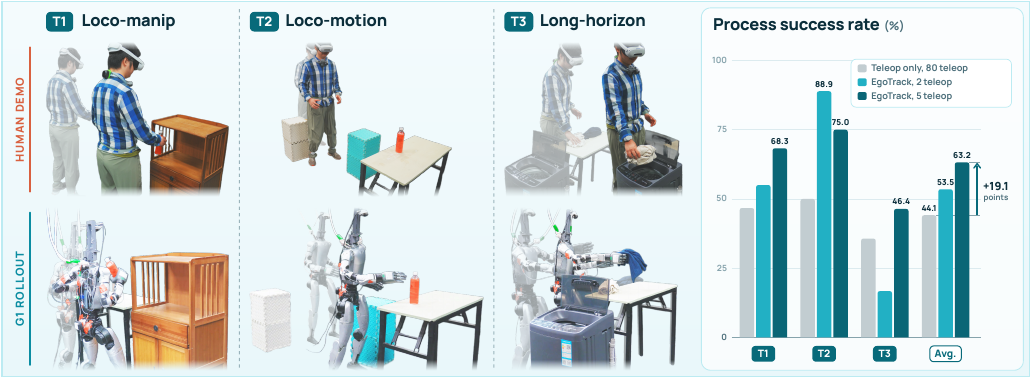}
    \caption{\textbf{Real-world tasks and results.} Left: human demonstrations and G1 rollouts. Right: process success rates for \method with 2 or 5 teleoperated demonstrations per task versus 80 for teleoperation alone.}
    \label{fig:rollouts}
\end{figure}

\paragraph{Robot and tasks.}
We use a 29-DoF Unitree G1 with a downward-pitched RealSense D435 camera, a camera-mounted VIVE tracker for horizontal localization, and a Revo1 right hand. The policy and BFM run on one RTX~4090 workstation. We evaluate three tasks (Fig.~\ref{fig:rollouts}): \textbf{T1 Loco-manip}, grasping a bottle, turning and walking to a shelf, and placing it; \textbf{T2 Loco-motion}, walking to a table and grasping a red bottle; and \textbf{T3 Long-horizon}, grasping clothes and loading them into a washer. T1 combines locomotion with object transport, T2 evaluates approach and grasp, and T3 involves extended interaction with a deformable object.

\paragraph{Post-training data.}
For each task, we collect 80 teleoperated robot demonstrations using PICO through the BFM (Sec.~\ref{sec:method_infra}). A second data source consists of egocentric human recordings converted into robot observations, states, and action commands. After conversion and filtering, \capturedata provides 92, 86, and 96 demonstrations for T1, T2, and T3, respectively: 274 demonstrations totaling approximately 2.0\,h. These task-specific converted datasets are used throughout the human-data experiments. The conversion yields are reported in Sec.~\ref{sec:exp_data}.

\paragraph{Training configurations.}
Each task has its own policy; all variants share the architecture and execution layer. \textbf{Teleop only} uses 2, 5, or 80 teleoperated demonstrations per task with the same training setup across these three budgets. \textbf{\method, $k$ teleop} uses the task's full converted dataset together with $k\in\{2,5\}$ robot demonstrations. Five is the default, with a natural robot-frame share of 5--7\%. The \textbf{25\% and 50\% mixing variants} use all 80 robot demonstrations and the same converted dataset, resampled to the specified robot-frame share. Converted-data variants share a 12K-step post-training schedule and, unless otherwise stated, start from the checkpoint after 80K steps of pretraining on \pretraindata. The \textbf{no-public-pretraining variant} uses the default five-teleop data recipe but skips this stage, retaining the Wan2.2 video-expert and interpolated action-expert initialization.

\paragraph{Evaluation.}
We evaluate each policy over 12 trials per task. We report the \emph{process success rate}, the mean over trials of a process score that credits progress through predefined task stages, and the \emph{overall} success rate, the fraction of trials that reach the final stage. Avg.\ is the unweighted mean across the three tasks.

\subsection{Real-World Performance with Limited Teleoperation (Q1)}
\label{sec:exp_transfer}

\begin{table}[htbp]
\centering
\small
\setlength{\tabcolsep}{6pt}
\caption{\textbf{Real-world results (Q1).} Process and overall success rates (\%) over 12 trials per task. \#Teleop counts teleoperated demonstrations per task. \method also uses public-data pretraining and the converted human demonstrations for each task (92/86/96 for T1/T2/T3).}
\label{tab:main}
\begin{tabular}{lccccccccc}
\toprule
& & \multicolumn{4}{c}{\textbf{Process (\%)}} & \multicolumn{4}{c}{\textbf{Overall (\%)}} \\
\cmidrule(lr){3-6}\cmidrule(lr){7-10}
\textbf{Method} & \textbf{\#Teleop} & T1 & T2 & T3 & Avg. & T1 & T2 & T3 & Avg. \\
\midrule
Teleop only & 2 & 0.0 & 47.2 & 0.0 & 15.7 & 0.0 & 8.3 & 0.0 & 2.8 \\
Teleop only & 5 & 29.2 & 52.8 & 16.7 & 32.9 & 0.0 & 25.0 & 0.0 & 8.3 \\
Teleop only & 80 & 46.7 & 50.0 & 35.7 & 44.1 & 33.3 & 16.7 & \textbf{8.3} & 19.4 \\
\midrule
\method & 2 & 55.0 & \textbf{88.9} & 16.7 & 53.5 & 16.7 & \textbf{66.7} & 0.0 & 27.8 \\
\rowcolor{rowhl}\method & 5 & \textbf{68.3} & 75.0 & \textbf{46.4} & \textbf{63.2} & \textbf{58.3} & 50.0 & \textbf{8.3} & \textbf{38.9} \\
\bottomrule
\end{tabular}
\end{table}

\paragraph{Matching the teleoperation budget.}
With five teleoperated demonstrations per task, \method achieves 63.2\% mean process success versus 32.9\% for teleoperation alone (Table~\ref{tab:main}). \method completes 14 of 36 trials (38.9\%) and the baseline completes 3 (8.3\%). With two teleoperated demonstrations per task, \method achieves 53.5\% mean process success and completes 10 trials, compared with 15.7\% and one trial for the baseline.

\paragraph{Comparison with 80 teleoperated demonstrations.}
With five teleoperated demonstrations per task, \method achieves higher process scores on all three tasks (63.2\% versus 44.1\% on average, Fig.~\ref{fig:rollouts}). It completes twice as many trials (14 versus 7), with the gains on T1 and T2.

\paragraph{Robot-data composition.}
\label{sec:exp_mix}
With the full pool of 80 robot demonstrations, increasing the robot-frame share from 25\% to 50\% reduces average process success from 55.1\% to 48.4\%, mainly through T3 (47.6\% to 28.6\%), while T1 changes little (Tab.~\ref{tab:ablation}). Overall success falls from 30.6\% to 11.1\%. The default five-teleop recipe achieves the highest average among the tested settings, while the 25\% variant performs best on T3. The 25\%-versus-50\% comparison uses identical data pools; comparisons with the default also change the number of robot demonstrations. We therefore interpret the latter as comparisons between post-training recipes.

\subsection{Effect of Public-Data Pretraining (Q2)}
\label{sec:exp_pretrain}

\begin{table}[htbp]
\centering
\small
\setlength{\tabcolsep}{6pt}
\caption{\textbf{Adaptation and pretraining variants (Q1, Q2).} Process and overall success rate (\%), as in Tab.~\ref{tab:main}. Share is the fraction of robot frames sampled during post-training. All variants use the full converted dataset for each task. The default and no-public-pretraining variants use five robot demonstrations; the mixing variants use 80.}
\label{tab:ablation}
\begin{tabular}{lccccccccc}
\toprule
& & \multicolumn{4}{c}{\textbf{Process (\%)}} & \multicolumn{4}{c}{\textbf{Overall (\%)}} \\
\cmidrule(lr){3-6}\cmidrule(lr){7-10}
\textbf{Variant} & \textbf{Share} & T1 & T2 & T3 & Avg. & T1 & T2 & T3 & Avg. \\
\midrule
\rowcolor{rowhl}\method (default) & 5--7\% & \textbf{68.3} & \textbf{75.0} & 46.4 & \textbf{63.2} & \textbf{58.3} & \textbf{50.0} & \textbf{8.3} & \textbf{38.9} \\
\addlinespace[2pt]
\multicolumn{10}{l}{\emph{Robot-data composition (Q1)}} \\
\quad 80 teleop & 25\% & 56.7 & 61.1 & \textbf{47.6} & 55.1 & 33.3 & \textbf{50.0} & \textbf{8.3} & 30.6 \\
\quad 80 teleop & 50\% & 58.3 & 58.3 & 28.6 & 48.4 & 16.7 & 16.7 & 0.0 & 11.1 \\
\addlinespace[2pt]
\multicolumn{10}{l}{\emph{Public-data pretraining (Q2)}} \\
\quad w/o pretrain & 5--7\% & 58.3 & 55.6 & 26.2 & 46.7 & 16.7 & 25.0 & 0.0 & 13.9 \\
\bottomrule
\end{tabular}
\end{table}

\paragraph{Controlled comparison.}
We test whether converted public demonstrations provide a useful initialization for adaptation to the three real-robot tasks. The default and no-public-pretraining variants use identical task-specific converted data, five robot demonstrations per task, and the same 12K-step post-training schedule, architecture, and execution layer. They differ in the additional 80K-step pretraining stage on \pretraindata. The baseline retains the Wan2.2 video-expert and interpolated action-expert initialization, so this comparison evaluates the contribution of our public-data stage beyond that shared initialization, at a fixed downstream-training budget.

\paragraph{Process and overall success.}
Pretraining increases average process success from 46.7\% to 63.2\%, a gain of 16.5 percentage points (Tab.~\ref{tab:ablation}). T1 improves from 58.3\% to 68.3\%, T2 from 55.6\% to 75.0\%, and T3 from 26.2\% to 46.4\%. The largest gains occur on both the approach-and-grasp task and the longer clothes-loading task, showing that the benefit extends across different behaviors within the evaluated suite. Average overall success also increases from 13.9\% to 38.9\%, a gain of 25.0 percentage points. The improvement holds for both overall success and task progress.

These results support using converted public data before task-specific adaptation with limited robot supervision. The downstream gains are observed after both variants receive the same task-specific supervision. On T3, however, overall success improves only from 0.0\% to 8.3\%, despite the larger increase in process success. Pretraining helps the policy progress further on this task, while its overall success remains low.

\subsection{Alignment with Robot Execution (Q3)}
\label{sec:exp_alignment}

\begin{table}[htbp]
\centering
\small
\setlength{\tabcolsep}{6pt}
\caption{\textbf{Tracking accuracy of ILC-compensated commands.} Mean wrist error against the retargeted targets in simulated BFM rollouts, pooled over both wrists and 283 segments. Iteration~0 sends the targets directly; Selected keeps, per segment, the iteration with the lowest position score. Bold: column minimum.}
\label{tab:ilc_compensation}
\begin{tabular}{lcccccccc}
\toprule
& \multicolumn{4}{c}{\textbf{Position (cm)}} & \multicolumn{4}{c}{\textbf{Rotation ($^\circ$)}} \\
\cmidrule(lr){2-5}\cmidrule(lr){6-9}
\textbf{Iteration} & T1 & T2 & T3 & All & T1 & T2 & T3 & All \\
\midrule
0 (direct) & 8.47 & 6.25 & 9.53 & 8.56 & 21.8 & 30.8 & 28.0 & 26.8 \\
1 & 5.26 & 3.56 & 5.43 & 5.00 & 18.1 & 25.5 & 22.7 & 22.0 \\
2 & 3.47 & 2.98 & 3.51 & 3.39 & 14.1 & 21.4 & 18.5 & 17.9 \\
3 & 3.20 & 3.60 & 3.54 & 3.46 & \textbf{10.3} & \textbf{17.3} & \textbf{15.1} & \textbf{14.2} \\
\midrule
\rowcolor{rowhl}Selected & \textbf{3.08} & \textbf{2.63} & \textbf{3.28} & \textbf{3.09} & 11.2 & 20.0 & 16.6 & 15.8 \\
\bottomrule
\end{tabular}
\end{table}

\paragraph{Motion-label alignment.}
Retargeted wrist trajectories specify the desired motion, while the BFM controller determines the motion realized from the supplied commands. We evaluate this discrepancy through closed-loop simulated replay. Table~\ref{tab:ilc_compensation} reports mean wrist errors pooled over valid timesteps of both wrists across 283 evaluated segments. Directly using the targets as commands yields 8.56\,cm pooled position error. ILC reduces this to 5.00\,cm after one update and 3.39\,cm after two, demonstrating that command compensation substantially improves target tracking within the simulated execution layer.

\paragraph{Iteration selection.}
The third fixed update increases pooled position error to 3.46\,cm, although rotation error continues to decrease, reaching $14.2^\circ$ from $26.8^\circ$ initially. The positional response also differs across tasks: T1 improves further, while T2 and T3 worsen. We therefore select an iterate separately for each segment using its median plus half its 90th-percentile position error, accounting for both typical tracking and larger deviations. Selection achieves the lowest mean position error on every task: 3.08, 2.63, and 3.28\,cm on T1--T3, and 3.09\,cm overall, a 63.9\% reduction from direct commands. The selected rotation error is $15.8^\circ$, illustrating the trade-off associated with a position-based selection objective. These results support choosing compensated commands according to the resulting tracking quality instead of applying a fixed number of updates to every segment.

\paragraph{Consistent commands, states, and observations.}
Alignment also requires observations and robot states to correspond to the trajectory generated by those commands. We pair the selected compensated commands with the resulting simulated states and use the executed head-camera poses to reconstruct the images (Sec.~\ref{sec:method_capture}). Each training observation thus corresponds to its paired robot state from the same simulated rollout. Across tasks, median human-to-robot camera offsets span 10.1--18.3\,cm in translation and $8.0^\circ$--$18.6^\circ$ in rotation, indicating an appreciable viewpoint mismatch. Reconstructing observations along the executed camera trajectory addresses that mismatch geometrically, complementing the command-tracking correction quantified above.

\paragraph{Public-data geometry.}
A separate retargeting audit samples 400 converted episodes per subset. On rows passing the geometric gates, median palm-position solver residuals are below 0.2\,cm for EgoDex and approximately 1\,cm for Nymeria. These measurements assess geometric retargeting quality, while the task-data replay above evaluates tracking through the controller.

\subsection{Post-Training Data Yield and Quality (Q4)}
\label{sec:exp_data}

Across the three tasks, the pipeline converts 306 uploaded human recordings into 274 usable post-training demonstrations, giving an export rate of 89.5\% and approximately 2.0\,h of training data. This rate accounts for conversion and quality filtering, with recordings discarded before upload excluded from the denominator.

The exported count is tied to an explicit tracking-quality requirement: retained demonstrations must satisfy a 5\,cm threshold on the 95th-percentile wrist-position error. This gate constrains the upper tail of tracking error in the conversion rollouts, complementing the mean-error analysis in Q3. The reported yield therefore measures the availability of supervision after a specified quality check. It shows that the pipeline retains most uploaded demonstrations while enforcing the tracking criterion on the exported data.

Human demonstrations can be recorded without operating the robot, while conversion and filtering proceed offline. This separates acquisition from the computation needed to produce robot-compatible supervision. The resulting 86--96 demonstrations per task form the converted-data pools used in our post-training experiments. Their use with two or five robot demonstrations in Q1 connects the conversion analysis to real-robot learning, demonstrating the practical value of the exported data within the evaluated task suite.

\subsection{Bimanual Box Lifting}
\label{sec:additional_real}

We also evaluate a fourth task in which the G1 squats and lifts a box with both hands (Appendix~\ref{sec:app_box}). With 40 converted human demonstrations and five teleoperated demonstrations, \method completes 12 of 15 trials. The two teleoperation-only policies, trained with five and 35 demonstrations respectively, each complete zero of 15 trials. We report this task separately because its training budgets and number of trials differ from those of the three primary tasks.

\section{Conclusion}
\label{sec:conclusion}

\method uses a shared BFM-native action space to connect public-data pretraining with task adaptation. We preserve the recorded viewpoint when learning from public videos. For task adaptation, we reconstruct the view from the camera poses the robot reaches in simulation. \infra keeps images, states, and commands aligned from capture through closed-loop deployment. With the same task-specific data and post-training schedule, public-data pretraining improves mean process success by 16.5 percentage points and task completion by 25.0 points across three real-world tasks.

\paragraph{Limitations.}
We evaluate one robot platform on three primary tasks and a separate box-lifting task. The gains are concentrated in the two bottle tasks. We train a separate policy for each task. We have yet to test transfer to unseen real-world tasks or compare against external methods on the robot. Public-data labels are kinematic. We measure how ILC affects tracking in simulation, but the contribution of each alignment step to real-robot performance remains open. Deployment relies on an external VIVE tracker for horizontal position.

\pdfbookmark[1]{References}{references}
{\fontsize{9.7}{11.25}\selectfont
\setlength{\parskip}{0pt}
\bibliographystyle{unsrt}
\bibliography{egotrack}
}
\clearpage
\appendix
\section*{Appendix}
\EgoTrackStartSupplement
\section{Action Space Details}
\label{sec:app_action}

\paragraph{Kinematic chunk integration.}
Given the world-frame poses $\T^j_t = (\Rot^j_t, \p^j_t) \in \mathbb{SE}(3)$ of the five keypoints and a predicted chunk $\mathbf{M}_t = (\mathbf{m}_t, \dots, \mathbf{m}_{t+H-1})$, we recover the trajectory by applying the inverse of Eq.~\eqref{eq:action} at each step:
\begin{equation}
\begin{aligned}
\p^j_{t+1} &= \p^j_t + \Rot^{\pel}_t\,\Delta\p^j_t,\\
\Rot^j_{t+1} &= \Rot^{\pel}_t \exp\!\big([\Delta\boldsymbol{\phi}^j_t]_\times\big)\,\Rot^{\pel\top}_t\,\Rot^j_t.
\end{aligned}
\label{eq:integrate}
\end{equation}
Here $[\cdot]_\times: \R^3 \to \R^{3\times 3}$ maps a rotation vector to its skew-symmetric matrix. The pelvis ($j = \pel$) is itself one of the keypoints, so within each step all five increments use the pelvis orientation $\Rot^{\pel}_t$ already known at the step start, and the integrated pelvis pose provides the reference frame for the next step. The policy server also returns the keypoint poses at the observation time in the corresponding pelvis frame. The execution layer uses that frame's world transform to integrate the chunk and handles the grip commands (Sec.~\ref{sec:app_exec}).

\paragraph{Keypoints and state.}
On the deployed robot, the palm keypoint is the Revo1 grasp control point and the ankle keypoint is the ankle-roll link. The fixed pose of the palm in the wrist-yaw link frame has translation $(0.1006, \pm0.0030, \mp0.0012)$\,m (upper signs for the left hand) and rotation about the wrist-frame $x$ axis ($-90^\circ$ for the left hand, $90^\circ$ for the right). The state $\mathbf{s}_t \in \R^{36}$ stacks nine entries for each of the four non-pelvis keypoints, in the order left palm, right palm, left ankle, right ankle. The nine entries are the position $\Rot^{\pel\top}_t(\p^j_t-\p^{\pel}_t)$ and the first two columns of the rotation matrix $\Rot^{\pel\top}_t\Rot^j_t$, concatenated in column order. The motion command $\mathbf{m}_t$ and state $\mathbf{s}_t$ are normalized per dimension to $[-1,1]$ using the 1st and 99th percentiles of the training data.

\paragraph{Relation to the BFM input.}
The Behavior Foundation Model (BFM, ScaleBFM~\cite{zeng2026scaling}) tracks 14 links; in its five-point mode it receives targets only for the pelvis, the two wrist-yaw links, and the two ankle-roll links. To get the wrist pose for a world-frame palm target, we compose the palm pose on the right with the inverse of the palm's fixed pose in the wrist frame. The six look-ahead slots (0, 20, 40, 60, 80, and 200\,ms) are filled from the trajectory ledger as described in Sec.~\ref{sec:app_exec}.

\section{Public-Data Alignment Details}
\label{sec:app_public}

\paragraph{Cameras.}
Nymeria frames are taken from the Aria RGB stream at 10\,Hz and resized to $224{\times}224$; the G1 arms are rendered with the per-frame Fisheye624 calibration of the Aria device. EgoDex frames ($1920{\times}1080$, rectilinear pinhole) are sampled to 10\,Hz and resized to $224{\times}224$ without cropping (non-uniform scaling). The virtual head camera is a rigid head-top mount 0.58\,m above the G1 torso link, with a clip-specific downward pitch chosen from $\{0^\circ, 5^\circ, \dots, 25^\circ\}$.

\paragraph{Models.}
Wearer segmentation uses SAM~3.1~\cite{carion2025sam3} with the text prompts ``hand'' and ``sleeve'', association to the projected motion-capture skeleton, CoTracker3~\cite{karaev2024cotracker3} point tracks, and SAM~2.1 (Hiera-L)~\cite{ravi2024sam2} refinement prompted by track-warped masks. Robot rendering uses MuJoCo~\cite{todorov2012mujoco} with headless GPU EGL and $4{\times}$ multisample anti-aliasing. Inpainting uses E2FGVI-HQ~\cite{li2022e2fgvi} on 90-frame chunks with a 15-frame linear cross-fade; only the masked wearer pixels that the rendered G1 arm does not cover are taken from its output. Depth ordering uses Depth Anything~3 Small~\cite{lin2025depth3} on 16-frame windows.

\paragraph{Retargeting and gates.}
The 50\,Hz trajectory optimization is a sequential quadratic program over 30\,s windows, solved in blocks of up to 1,000 steps with 150 steps of overlap and a self-collision penetration limit of 5\,mm on the robot meshes. Rows (one per 10\,Hz frame) are filtered by palm tracking, joint dynamics, and arm visibility. The palm position and rotation error limits are 5\,cm and $20^\circ$ for EgoDex, and 12\,cm and $40^\circ$ for Nymeria. Persistent mesh intersections also exclude rows in EgoDex. In Nymeria, failed foot tracking masks the affected ankle commands, and a mesh intersection at either endpoint of a 50\,Hz step masks all motion entries for that step. Neither mask drops a row on its own. Tab.~\ref{tab:retarget} reports solver residuals on the retained rows.

\begin{table}[htbp]
\centering
\small
\setlength{\tabcolsep}{6pt}
\caption{\textbf{Retargeting fidelity on pretraining episodes.} Error between robot forward kinematics and human-derived palm targets across 400 randomly sampled episodes per subset, on rows that pass the geometric gates (reported as left / right palm; p50/p95: 50th/95th percentiles).}
\label{tab:retarget}
\begin{adjustbox}{max width=\linewidth}
\begin{tabular}{@{}lcccc@{}}
\toprule
& \multicolumn{2}{c}{\textbf{Position (cm)}} & \multicolumn{2}{c}{\textbf{Rotation (${}^\circ$)}} \\
\cmidrule(lr){2-3}\cmidrule(lr){4-5}
\textbf{Subset} & p50 & p95 & p50 & p95 \\
\midrule
EgoDex, Dex3 & 0.07 / 0.15 & 1.39 / 2.11 & 0.46 / 1.39 & 8.2 / 11.7 \\
EgoDex, Revo1 & 0.08 / 0.15 & 1.50 / 1.78 & 0.52 / 1.46 & 9.8 / 11.7 \\
Nymeria, Dex3 & 1.16 / 0.94 & 6.89 / 6.35 & 4.56 / 3.90 & 20.1 / 18.9 \\
Nymeria, Revo1 & 0.95 / 0.80 & 6.11 / 5.47 & 3.94 / 3.51 & 18.8 / 18.6 \\
\bottomrule
\end{tabular}
\end{adjustbox}
\end{table}

\paragraph{Throughput.}
On one A100, the segmentation, tracking, inpainting, and depth-estimation stages for a 30\,s clip take about 3\,min, and rendering and compositing both hands add another 20 to 37\,s. On a workload of 13 Nymeria windows (6.3 source minutes), the end-to-end cost with two pipelines on one A100 is 5.6 GPU-minutes per source minute.

\section{Language Annotation of Public Data}
\label{sec:app_annotation}

\paragraph{Annotation model.}
Task and subtask instructions are generated by the vision-language model Qwen3.5-397B-A17B~\cite{qwen2026qwen35} with its thinking mode disabled. The model is served with vLLM on nodes of eight A100-80GB GPUs, with the weights quantized to block-wise FP8 at load time; one node annotates about 7.6K clips per hour.

\paragraph{Clips.}
We annotate source windows rather than individual renderings, so the Dex3 and Revo1 versions share an annotation. Merging duplicate Nymeria windows yields 292,273 clips of 6 to 30\,s. We exclude Nymeria recordings with only a session-level activity label, leaving 268,715 clips for annotation.

\paragraph{Model input.}
Each request contains one frame per second, capped at 24 evenly spaced frames for longer clips, each preceded by its time stamp. The frames come from the converted episodes, so the wearer's hands appear as rendered robot hand models, which the prompt states explicitly. Frames are upscaled from 224 to 448\,px before encoding. The request also contains a camera line (Listing~\ref{lst:prompt_camera}) and two kinds of text (Listings~\ref{lst:prompt_reference} and~\ref{lst:prompt_motion}).
(i)~\emph{Reference text from the source dataset.} For EgoDex, this is the dataset's description of the whole recording where one is available; it may cover stages outside the clip. For Nymeria, it is the human-written narration of the clip (about one line per 5\,s) with its times; for the 22 recordings without such narration, it is the activity summary (about one line per 30\,s) with the human-written narration of the wearer's posture and arm and leg movements (about one line per 5\,s). Narration times are aligned to the clip with one clock offset per recording.
(ii)~\emph{A motion summary} computed from the 10\,Hz pelvis and palm poses that also enter the motion labels. It reports, in segments of at least 2\,s, whether the wearer walks (and in which direction), turns, or goes up or down. In segments of at least 3\,s, it reports which hands move relative to the body and whether each palm lies within $60^\circ$ of the camera's optical axis. The prompt uses this to attribute motion seen while both hands are out of view to other people.

\paragraph{Output and decoding.}
Decoding is constrained by a JSON schema: a task instruction and up to 12 subtasks. Each subtask has start and end times, a short note on what the frames show at its start and end, the instruction, and a self-reported basis (seen, reference, or inferred). Sampling uses temperature 0.1, top-$p$ 0.8, and top-$k$ 20. The prompt asks for subtasks that cover the whole clip without gaps (Listing~\ref{lst:prompt_main}); the boundaries are then adjusted to remove any gaps or overlaps.

\paragraph{Automatic revision.}
Rule-based checks flag the following problems:
\begin{itemize}
    \item subtasks shorter than 5\,s, or more than eight subtasks;
    \item subtasks that list several movements, and filler subtasks (\eg ``check'' or ``adjust'');
    \item numbers, distances, or angles in instructions, and instructions longer than 18 words;
    \item generic nouns (``object'', ``item''), vague verbs (``interact with'', ``manipulate''), and missing articles;
    \item subtasks that only hold something, and passive subtasks (watching, talking);
    \item a single subtask that repeats the task, and scene descriptions in the task;
    \item subtasks the model marked as inferred.
\end{itemize}
A flagged answer is returned to the model with a message naming each problem (Listing~\ref{lst:prompt_repair}), for up to two rounds. A revision replaces the answer only if it has fewer problems or fewer subtasks. Subtasks that remain shorter than 5\,s are then merged into the shorter of their available neighbors.

\paragraph{Error screening.}
A separate request gives the model the same frames, camera line, and motion summary, along with the final annotation and any available Nymeria narration (Listing~\ref{lst:prompt_check}). It flags objects absent from both the frames and any available narration, incorrect or reversed actions, actions attributed to the wrong person, tasks that miss the main activity, and major timing errors. The model answers with one token under greedy decoding. The error score compares the probabilities of \texttt{wrong} and \texttt{ok} among the ten most likely tokens. An annotation is discarded if its score exceeds 0.955 for EgoDex or 0.92 for Nymeria. Only episodes whose annotation passes are used for pretraining (Tab.~\ref{tab:annotation}).

\begin{table}[htbp]
\centering
\small
\caption{\textbf{Annotation screening in the full run.} A clip is one source window. \emph{Total} also includes one kept Nymeria clip with untimed narration, not shown separately.}
\label{tab:annotation}
\begin{tabular}{@{}lrrr@{}}
\toprule
\textbf{Reference text} & \textbf{Clips} & \textbf{Kept} & \textbf{Kept (\%)} \\
\midrule
EgoDex, description & 192,770 & 149,780 & 77.7 \\
EgoDex, none & 1,789 & 1,593 & 89.0 \\
Nymeria, narration & 71,991 & 62,073 & 86.2 \\
Nymeria, activity summary & 2,164 & 1,666 & 77.0 \\
\midrule
Total & 268,715 & 215,113 & 80.1 \\
\bottomrule
\end{tabular}
\end{table}

\section{Task Demonstration Details}
\label{sec:app_capture}

Tab.~\ref{tab:data} summarizes the original public releases, the converted pretraining data, and the converted demonstrations used for task adaptation.

\begin{table}[htbp]
\centering
\small
\setlength{\tabcolsep}{6pt}
\caption{\textbf{Public source, pretraining, and post-training data.} \emph{Public source data} give the size of the original releases as reported by their authors (EgoDex: demonstrations; Nymeria: recording sequences); \pretraindata is converted from subsets of them. For \pretraindata, durations count retained frames at 10\,Hz separately for each of the two hand embodiments. A rendering with no retained rows is not exported. \emph{Total} sums the four rendered subsets. The \capturedata rows count exported episodes, with durations computed at the 49.6\,Hz action rate. n/a: not applicable.}
\label{tab:data}
\begin{adjustbox}{max width=\linewidth}
\begin{tabular}{@{}llrr@{}}
\toprule
\textbf{Dataset} & \textbf{Embodiment} & \textbf{Episodes / sequences} & \textbf{Duration} \\
\midrule
\multicolumn{4}{@{}l}{\emph{Public source data}} \\
EgoDex~\cite{hoque2025egodex} & human & 338,000 & 829\,h \\
Nymeria~\cite{ma2024nymeria} & human & 1,200 & 300\,h \\
\midrule
\multicolumn{4}{@{}l}{\emph{\pretraindata (Sec.~\ref{sec:method_public})}} \\
EgoDex & G1 + Dex3 & 124,645 & 419.8\,h \\
EgoDex & G1 + Revo1 & 124,251 & 417.8\,h \\
Nymeria & G1 + Dex3 & 29,372 & 121.4\,h \\
Nymeria & G1 + Revo1 & 29,652 & 124.0\,h \\
\cmidrule(lr){1-4}
Total & n/a & 307,920 & 1,083\,h \\
\midrule
\multicolumn{4}{@{}l}{\emph{\capturedata (Sec.~\ref{sec:method_capture})}} \\
T1 Loco-manip & G1 + Revo1 & 92 & 32.6\,min \\
T2 Loco-motion & G1 + Revo1 & 86 & 24.9\,min \\
T3 Long-horizon & G1 + Revo1 & 96 & 62.8\,min \\
\bottomrule
\end{tabular}
\end{adjustbox}
\end{table}

\paragraph{Hand registration.}
RTMPose~\cite{jiang2023rtmpose} detects the wrist and four knuckles in virtual pinhole crops around the wearer's arm mask. Each tracked PICO hand joint is moved onto the ray through its keypoint at unchanged range; outliers are rejected, and the correction is smoothed with a 0.4\,s Gaussian. The robot wrist target is the weighted Kabsch fit of ten robot hand landmarks onto the human's: palm center (weight 2), four finger roots (1.5), and five fingertips (1), with the robot fingers at the rendered closure. The fit enters as a correction of the camera-derived label in the label's wrist frame. This correction is interpolated across hand-tracking dropouts and smoothed with a 0.15\,s Gaussian. Median fit residuals are 0.7\,cm at the palm, 0.6 to 0.9\,cm at the finger roots, and 1.6 to 2.5\,cm at the fingertips; the fit moves the label target by a median of 3.2\,cm and $17^\circ$.

\paragraph{Grip labels.}
Points on the object patch touched by the hand are tracked with dense optical flow and a forward-backward check. A contact run of at least 1\,s becomes a hold when at least 30\% of the touched points (weighted quantile) move with the palm and the palm carries the object far enough. The object starts to move when the touched points shift 5\,px for three frames against an object-free background ring, a comparison that cancels head motion. The close is placed where the palm stops at the object, no earlier than 1\,s before that motion onset; the release is placed where the aperture opens or the palm leaves the object. A per-task profile sets the SAM~3.1 object prompt and a few thresholds: the minimum carry is 3\,cm for \textbf{T2}, whose segments end right after the grasp, and on \textbf{T3} the close and release follow the fingers, because SAM loses the white cloth on the white table. The robot hand closure during a hold matches the human thumb-finger span.

\paragraph{Feet.}
Stances (ankle speed below 0.15\,m/s) are frozen flat on the floor. One heading and offset per session moves the median stance onto that measured on the real G1 during teleoperation. After this session-level alignment, the ankle motion is re-synthesized as discrete single-foot steps with at least 40\,ms of double support and a 3 to 5\,cm swing apex. On \textbf{T1} this gives a median step length of 14.5\,cm and no rows with both feet in the air.

\paragraph{BFM compensation.}
Each segment becomes a five-point reference. The pelvis is locked to the camera, with yaw rate limited to $5^\circ$/s in double support, and the limbs are posed by inverse kinematics. We replay the segment in MuJoCo with the deployed BFM checkpoint. We reject a replay if the pelvis drops below 0.45\,m or tilts more than $45^\circ$, or if the replay covers less than 98\% of the segment.

For each replay $k$, iterative learning control measures the world-frame position error (simulated minus target) and the wrist rotation error $\Log(\Rot_{\mathrm{sim}}\Rot_{\mathrm{target}}^\top)$. To obtain corrections $\mathbf{c}_p^{(k)}(t)$ and $\mathbf{c}_R^{(k)}(t)$, we advance the error traces by 60\,ms to compensate for tracking lag, smooth them with a Gaussian of standard deviation 0.25\,s, and scale by 0.6. The corrections are capped per iteration at 5\,cm and $10^\circ$ for the wrists and 8\,cm for the pelvis. The next position and wrist rotation commands are
\begin{equation*}
\begin{aligned}
\p^{(k+1)}(t) &= \p^{(k)}(t) - \mathbf{c}_p^{(k)}(t),\\
\Rot^{(k+1)}(t) &= \exp\!\big(-[\mathbf{c}_R^{(k)}(t)]_\times\big)\,\Rot^{(k)}(t),
\end{aligned}
\end{equation*}
with the total position offset from the target capped at 10\,cm for the wrists and 15\,cm for the pelvis.

We select the best of four rollouts ($k\in\{0,1,2,3\}$) by minimizing the median plus half the 90th percentile of the per-frame wrist position error. Segments whose 95th-percentile wrist position error exceeds 5\,cm are dropped; on T1, this gate rejects 7 of 99 candidates. Tab.~\ref{tab:capture} summarizes the conversion per task. The measured state lags the command by 120\,ms on the robot versus 40\,ms in simulation. To account for the difference, export pairs the simulated state two action steps before each time index with the command two steps after it.

\begin{table}[htbp]
\centering
\small
\setlength{\tabcolsep}{6pt}
\caption{\textbf{Per-task conversion statistics for \capturedata.} T1: Loco-manip; T2: Loco-motion; T3: Long-horizon (Sec.~\ref{sec:exp_setup}). The first row gives exports out of processed segments. Wrist and pelvis position errors are medians of per-episode medians over the kept episodes, before compensation and after iterate selection. Tab.~\ref{tab:ilc_compensation} instead reports wrist errors pooled over timesteps of 283 evaluated segments. View offset gives the median rotation angle and translation distance between the chest camera and the executed robot head camera.}
\label{tab:capture}
\begin{tabular}{@{}lccc@{}}
\toprule
& \textbf{T1} & \textbf{T2} & \textbf{T3} \\
\midrule
Kept episodes / segments & 92 / 99 & 86 / 86 & 96 / 97 \\
Duration (min) & 32.6 & 24.9 & 62.8 \\
\midrule
Wrist L/R before (cm) & 8.3 / 8.7 & 5.1 / 6.6 & 9.4 / 9.7 \\
Wrist L/R after (cm) & 2.7 / 2.4 & 2.0 / 2.5 & 2.7 / 2.7 \\
Pelvis before (cm) & 8.1 & 8.6 & 7.8 \\
Pelvis after (cm) & 3.6 & 3.6 & 2.5 \\
\midrule
View offset ($^\circ$ / cm) & 8.0 / 10.1 & 16.4 / 18.3 & 18.6 / 17.4 \\
\bottomrule
\end{tabular}
\end{table}

\paragraph{Rendering.}
Depth Anything~3 Large (metric)~\cite{lin2025depth3} predicts per-frame depth at 336\,px. Its scale drifts between frames, so each frame is rescaled by one factor so that its static pixels agree with the per-pixel temporal median over a window of $\pm3$ frames (log-median, two passes). One metric scale per segment is the median ratio between the camera-to-wrist distance and the predicted depth at the wrist pixel, clipped to 0.75 to 1.33. While a hand holds an object, the depth of the points within 20\,cm of that wrist is rescaled to the wrist distance. Pixels nearer than 0.35\,m (the wearer's own body) and depth edges are discarded. The remaining points are splatted into the robot camera with a z-buffer, small cracks are closed, and colors are sampled back from the recording with an occlusion test. Re-projection holes are filled by E2FGVI~\cite{li2022e2fgvi}. SAM~3.1 segments the wearer's arms and body in the re-projected video, and DiffuEraser~\cite{li2025diffueraser} at 448\,px with a ProPainter~[S2] prior fills that region. The view is finally rotated from the nominal $53^\circ$ pitch of the chest-mounted capture camera to the $50^\circ$ pitch of the robot head camera, fitted to the teleoperation videos, and the whole G1, with per-part colors fitted to real head-camera images, is drawn at the BFM-executed joints. Occluders come from the depth-ordered foreground of the render. One segment takes 13 to 29\,min on one cluster GPU worker.

\section{Model and Training Details}
\label{sec:app_model}

\paragraph{Architecture.}
The video expert (Wan2.2-TI2V-5B~\cite{wan2025}, 5B parameters) has 30 layers with hidden size 3072, feed-forward network (FFN) size 14336, and 24 heads of dimension 128. The action expert (about 1B parameters) has 30 layers with hidden size 1024 and FFN size 4096, and it shares the 24-head attention of the video expert in every layer. The variational autoencoder (VAE) encodes a $224{\times}224$ frame as a $14{\times}14{\times}48$ latent, which yields 49 tokens after $2{\times}2$ patching. In time, 9 input frames encode to 3 latent frames, for 147 video tokens. The text encoder (umT5~\cite{chung2023unimax}, up to 128 tokens) and the VAE are frozen.

\begin{table}[htbp]
\centering
\small
\setlength{\tabcolsep}{6pt}
\caption{\textbf{Training hyperparameters.} Columns: Stage~1 pretraining and Stage~2 task adaptation (post-training); shared settings appear below the horizontal rule. A post-training window holds 1 current and 8 future frames. $p$: share of samples whose state token is dropped or whose state is perturbed; $\sigma$: standard deviation of the state noise, in normalized units. n/a: not applicable.}
\label{tab:hparams}
\begin{adjustbox}{max width=\linewidth}
\begin{tabular}{@{}lll@{}}
\toprule
& \textbf{Pretraining} & \textbf{Post-training} \\
\midrule
Initialization & \makecell[l]{Wan2.2-TI2V-5B\\ + action expert} & pretrained, 80K steps \\
Window horizon & 3.2\,s; 9 frames at 2.5\,Hz & 0.81\,s; 9 frames at 9.92\,Hz \\
Motion chunk & $160{\times}30$D at 50\,Hz & $40{\times}32$D at 49.6\,Hz \\
State $\mathbf{s}_t$ & 36D, state-token drop $p{=}0.3$ & 36D, noise $p{=}0.3$, $\sigma{=}0.1$ \\
Augmentation & n/a & roll $\pm6^\circ$, color jitter \\
Spatial loss & $\lambda_{\mathrm{sp}}{=}0.1$ from step 10K & \makecell[l]{$\lambda_{\mathrm{sp}}{=}0.1$,\\ 20\% of patches at random} \\
Training steps & 80K & 12K \\
Global batch & 768 (96 A100) & 256 (16 A100) \\
\midrule
Optimizer & \multicolumn{2}{l}{AdamW~[S1], $(\beta_1,\beta_2){=}(0.9,0.95)$, weight decay $10^{-5}$;} \\
 & \multicolumn{2}{l}{gradient clipping 1.0} \\
Learning rate & \multicolumn{2}{l}{$10^{-4}$, 5\% warm-up, cosine to $10^{-6}$} \\
Precision & \multicolumn{2}{l}{bf16 (bfloat16) compute, fp32 (float32) optimizer states} \\
Flow-matching discretization & \multicolumn{2}{l}{1,000 steps, time shift 5} \\
\bottomrule
\end{tabular}
\end{adjustbox}
\end{table}

\section{Pretraining Recipe}
\label{sec:app_pretrain}

Stage~1 trains on the four subsets of \pretraindata listed in Tab.~\ref{tab:data}; optimization settings are in Tab.~\ref{tab:hparams}. Stage~1 pretraining takes about 58\,h at 0.38 steps/s on 96 A100 GPUs.

\paragraph{Windows and sampling.}
The four subsets are concatenated without per-subset weights. A training window is any 33 consecutive 10\,Hz rows (3.2\,s) inside one annotated episode; windows that would need padding are skipped. The video expert sees every fourth row (9 frames at 2.5\,Hz), and the action expert sees the 160 motion steps at 50\,Hz that span the same rows, without the two grip commands that task adaptation adds.

\paragraph{Instruction per window.}
Each annotated episode has one task instruction and timed subtask instructions that cover it without gaps (Sec.~\ref{sec:app_annotation}). A window is conditioned on the subtask instruction when all of its frames lie inside one subtask, and on the task instruction otherwise. The roughly $2{\times}10^5$ distinct instruction strings are encoded during training by the frozen umT5 encoder.

\paragraph{Loss masks.}
A motion entry receives neither noise nor loss when (i)~the retargeting gates mark it invalid (Sec.~\ref{sec:app_public}); (ii)~it lies in a row with a fast head turn, which the G1 cannot follow because it has no neck; or (iii)~it is an EgoDex foot target in a fixed, pseudo-randomly chosen half of the EgoDex windows. The EgoDex feet are synthetic standing targets that barely move, so they would otherwise dominate the action loss. The normalization percentiles are computed without the masked entries (Sec.~\ref{sec:app_action}).

\paragraph{State.}
The palm entries of $\mathbf{s}_t$ come from the human palm targets and the ankle entries from the ankles of the retargeted robot, which remain reachable where the human ankle targets are invalid. Both are expressed in the current pelvis frame (Sec.~\ref{sec:method_model}). For 30\% of the samples, the state token is removed from the cross-attention of both experts, so that the policy is also trained without it.

\paragraph{Spatial reconstruction.}
The spatial loss $\mathcal{L}_{\mathrm{spatial}}$ starts at step 10K. We select one to three frames per window, using the same count on every GPU within a step. For each selected frame, we choose the SAM hand and object regions with probability 0.75 and the area outside them otherwise. We gray out half of the $32\times32$-pixel patches in the chosen area. The VAE separately encodes the masked input and unmasked target.

\section{Execution Layer and Infrastructure Details}
\label{sec:app_exec}

\paragraph{BFM-LocoIT.}
\label{sec:app_bfm}
For five-point tracking on the robot, we adapt the released ScaleBFM-M actor with BFM-LocoIT (Locomotion Instruct Tuning). We freeze the original actor, including its tokenizers, four transformer blocks, action head, and exploration noise. The adapter after block $l$ maps each token $\mathbf{x}$ to
\begin{equation}
\mathbf{x}' = \mathbf{x} + \tanh(g_l)\,\mathbf{W}^{(l)}_{\uparrow}\,\operatorname{ELU}\!\big(\mathbf{W}^{(l)}_{\downarrow}\,\operatorname{LN}(\mathbf{x})\big),
\label{eq:adapter}
\end{equation}
where $\operatorname{LN}$ is layer normalization without learned scale or bias, $\mathbf{W}^{(l)}_{\downarrow}$ and $\mathbf{W}^{(l)}_{\uparrow}$ project to 64 dimensions and back, and $g_l$ is a trainable scalar gate. Setting all gates to zero makes the adapters identity maps at initialization. The adapters add 132,356 trainable parameters, about 4.4\% of the actor's 3.0M frozen parameters.

We initialize the critic from the released BFM and train it alongside the adapters in IsaacLab using proximal policy optimization (PPO), five-point input, and the original full-body tracking rewards. A regularizer adds $0.1\,(1-\mathbf{z}_{5}^{\top}\mathbf{z}_{14})$ to the objective. Given the same proprioceptive history, the adapted actor with five reference links and the frozen actor with all 14 produce the unit-normalized 256-dimensional latents $\mathbf{z}_{5}$ and $\mathbf{z}_{14}$, respectively. Training runs for 3,000 PPO iterations with 8,192 parallel environments on four GPUs and 64 steps per environment per iteration. The adaptive-KL learning-rate schedule starts at $2\times10^{-5}$ for the adapters and $10^{-3}$ for the critic.

We train on 44,388 retargeted motion clips (105\,h) and validate on 5,535 (13.7\,h). Clips from the same subject or recording and clips with identical references stay in the same split. Terrain changes the simulated physics for 13,691 training and 1,288 validation clips without adding observation or action dimensions.

\begin{table}[htbp]
\centering
\small
\setlength{\tabcolsep}{6pt}
\caption{\textbf{BFM tracking with five-point input.} Mean errors on all 5,535 validation clips, including failures. Both actors receive reference targets for the pelvis, both wrists, and both ankles; errors are measured against the full-body reference. \emph{Original} denotes the released ScaleBFM-M; \emph{BFM-LocoIT} adds the adapters trained for 3,000 PPO iterations. L/R: left/right.}
\label{tab:bfm_tracking}
\begin{tabular}{@{}lcc@{}}
\toprule
\textbf{Error} & \textbf{Original} & \textbf{BFM-LocoIT} \\
\midrule
Five-point position (cm) & 22.0 & 7.6 \\
\quad Pelvis & 22.2 & 6.2 \\
\quad Wrist L / R & 22.5 / 22.6 & 7.5 / 7.8 \\
\quad Ankle L / R & 21.2 / 21.3 & 8.3 / 8.1 \\
All body links, position (cm) & 22.5 & 7.2 \\
Torso orientation (rad) & 0.287 & 0.111 \\
\bottomrule
\end{tabular}
\end{table}

\paragraph{BFM-LocoIT results.}
A validation clip counts as successful if the mean body-position error stays at or below 0.5\,m throughout the rollout. With both actors in five-point mode, BFM-LocoIT succeeds on 98.8\% of clips, versus 80.7\% for the released actor. The mean five-point position error falls from 22.0 to 7.6\,cm; the mean position error over all body links and the torso orientation error also decrease (Tab.~\ref{tab:bfm_tracking}).

\paragraph{Trajectory ledger.}
With preview lead $L=200\,\mathrm{ms}$, the ledger stores a target for time $u+L$ under key $u$. At control time $t$, for each look-ahead offset $d$ from Sec.~\ref{sec:app_action}, the BFM queries key $t+d-L$ to retrieve the target for $t+d$. The six slots thus span the next 200\,ms without querying a key later than $t$.

\paragraph{Chunk integration.}
Each chunk starts from the preceding chunk's prediction at the observation time (Sec.~\ref{sec:method_exec}) and is integrated with Eq.~\eqref{eq:integrate}. A new chunk replaces the stored trajectory from $\max(\mathrm{arrival},\mathrm{last\ read})-r$, where arrival and last read are the times at which the chunk arrives and at which the BFM last reads the ledger, and it is blended in over $b$ ($r{=}60$\,ms, $b{=}100$\,ms).

\paragraph{Anchors and guards.}
The start pose of each chunk is relaxed as $x\leftarrow x+\big(1-\exp(-\delta/\tau)\big)(x^\star-x)$, where $x$ is an anchored quantity, $x^\star$ its target, $\delta$ the elapsed time, and $\tau$ the time constant of that anchor. The anchors are the pelvis tilt of the training references, the measured floor for the lower ankle, a pelvis height above that ankle, the training distribution of ankle yaw relative to the pelvis, and the measured foot positions, with values and time constants in Tab.~\ref{tab:exec_params}. Stance width is limited with a short blend for the swing foot; in a session where the robot swayed in place after a wide side step, this reduces the commanded stance width (p50/p95/max) from 55/66/71\,cm to 43/46/49\,cm. A palm target that deviates from the measured palm by more than the restart threshold is restarted from the measured pose. The predicted right-hand grip is low-pass filtered and thresholded to open or close the hand. References that are non-finite, leave the kinematic envelope around the pelvis, exceed the speed limit, or jump between reads are rejected, and a chunk whose start drifts beyond the fault threshold from the measured pose triggers a fault. Faults, stale data, and missed ticks hand control to the BFM's standing mode.

\begin{table}[htbp]
\centering
\small
\setlength{\tabcolsep}{6pt}
\caption{\textbf{Closed-loop execution-layer parameters and safety envelopes.} Settings of the execution layer. $\tau$: time constant of the exponential relaxation; $r$ and $b$: revision window and blend duration.}
\label{tab:exec_params}
\begin{adjustbox}{max width=\linewidth}
\begin{tabular}{@{}ll@{}}
\toprule
\textbf{Parameter} & \textbf{Setting} \\
\midrule
Control grid & 20.158\,ms ($\approx 49.6$\,Hz; 50\,Hz nominal) \\
BFM window & 6 slots, ledger keys $t+d-L$ \\
Policy requests & at most 1 in flight; image age $\leq 150\,\mathrm{ms}$ \\
Revision / blend & $r = 60$\,ms / $b = 100$\,ms \\
Tilt anchor & roll $-0.9^\circ$, pitch $-3.4^\circ$, $\tau = 3$\,s \\
Floor / leg-height anchors & $0.742$\,m above the stance ankle, $\tau = 0.5$\,s \\
Ankle yaw / position anchors & $\tau = 1$\,s / $0.5$\,s \\
Stance width & 0.42 to 0.46\,m \\
Palm restart & $0.20$\,m or $35^\circ$ \\
Grip filter & low-pass $\tau = 0.1$\,s, threshold $0.5$ \\
Takeover from standing & 2\,s smooth blend \\
Reference guards & pelvis height 0.45 to 1.05\,m, speed ${\le}1.5$\,m/s; \\
 & hand / ankle ${\le}0.95$ / $1.10$\,m from pelvis; jump ${\le}0.15$\,m \\
Start-drift fault & $0.50$\,m or $60^\circ$ \\
\bottomrule
\end{tabular}
\end{adjustbox}
\end{table}

\paragraph{Anchor replay.}
We replay policy outputs recorded on the robot through the execution layer. In one replay without anchors, the commanded pelvis drops from 0.73\,m to 0.65\,m, and the median commanded ankle heights are 8.6 and 11.4\,cm below the floor. With anchors, the median commanded ankle height is 0.0\,cm (at most 1.1\,cm below the floor), and the commanded pelvis height stays between 0.72 and 0.75\,m.

\paragraph{Revision window.}
In replay of three recorded sessions, a longer revision window $r$ makes executed targets use newer images but changes the BFM's 200\,ms preview more (Tab.~\ref{tab:revise}). In closed-loop simulation, changes at $r=60\,\mathrm{ms}$ are within run-to-run variation. Across 32 fall-free runs on \textbf{T2}, leg joint acceleration rises by 21\% and 32\% at $r=120\,\mathrm{ms}$ and $r=180\,\mathrm{ms}$, respectively; torso angular rate rises by 18\% and 25\%. We use $r=60\,\mathrm{ms}$.

\begin{table}[htbp]
\centering
\small
\setlength{\tabcolsep}{6pt}
\caption{\textbf{Revision window trade-off.} Replay of three robot sessions; ranges over sessions. $r$: revision window; p95: 95th percentile. \emph{Image age}: median age of the image from which the currently executed target was predicted. \emph{Preview change}: p95 difference between the BFM's 200\,ms look-ahead target and the target finally executed at that time.}
\label{tab:revise}
\begin{tabular}{@{}ccc@{}}
\toprule
\textbf{$r$ (ms)} & \textbf{Image age (ms)} & \textbf{Preview change, p95 (mm)} \\
\midrule
0 & 521 to 566 & 1 to 3 \\
60 & 458 to 503 & 19 to 42 \\
120 & 401 to 447 & 48 to 125 \\
180 & 342 to 385 & 66 to 176 \\
\bottomrule
\end{tabular}
\end{table}

\paragraph{Runtime processes.}
The head camera streams at 60\,Hz into a shared-memory ring buffer, which the policy reads on each request. The BFM process performs inference with a TensorRT engine wrapped in a CUDA Graph and publishes proportional-derivative (PD) targets for the 29 joints on the 20.158\,ms grid. The joint bridge sends joint commands at 200\,Hz and stops permanently if the robot state is older than 200\,ms. The VIVE localization worker processes updates at about 100\,Hz. The right Revo1 hand receives open/close commands at 50\,Hz.

\section{Box Carrying}
\label{sec:app_box}
\begin{figure}[htbp]
\centering
\setlength{\tabcolsep}{1pt}
\begin{tabular}{@{}ccc@{}}
\includegraphics[width=0.32\linewidth]{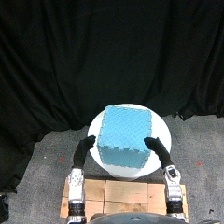} &
\includegraphics[width=0.32\linewidth]{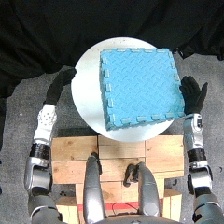} &
\includegraphics[width=0.32\linewidth]{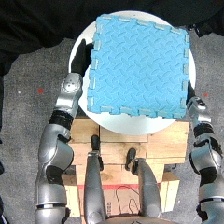} \\
\footnotesize Reach & \footnotesize Squat and grasp & \footnotesize Lift \\
\end{tabular}
\caption{\textbf{Box carrying from the head camera.} Three frames of a successful \method rollout: the robot reaches for the box, squats down to grasp it with both hands, and lifts it.}
\label{fig:box}
\end{figure}

We add a fourth real-robot task, \emph{Box carrying}, in which the robot squats down and picks up a box with both hands (Fig.~\ref{fig:box}). We compare \method, trained on 40 converted human demonstrations of this task and five teleoperated demonstrations, with teleoperation-only policies trained on 5 or 35 teleoperated demonstrations. Each policy is evaluated over 15 trials with the process and overall success rates of Sec.~\ref{sec:exp_setup} (Tab.~\ref{tab:box}). \method reaches 92.5\% process success and completes 12 of the 15 trials. Teleoperation only reaches 59.3\% process success with 35 demonstrations and 0.0\% with five, and completes no trial in either setting.

\begin{table}[htbp]
\centering
\small
\setlength{\tabcolsep}{6pt}
\caption{\textbf{Box carrying.} Process and overall success rate (\%, 15 trials). \#Teleop is the number of teleoperated demonstrations; \method also uses 40 converted human demonstrations of the task.}
\label{tab:box}
\begin{tabular}{@{}lccc@{}}
\toprule
\textbf{Method} & \textbf{\#Teleop} & \textbf{Process (\%)} & \textbf{Overall (\%)} \\
\midrule
Teleop only & 5 & 0.0 & 0.0 \\
Teleop only & 35 & 59.3 & 0.0 \\
\method & 5 & 92.5 & 80.0 \\
\bottomrule
\end{tabular}
\end{table}

\clearpage
\section{Real-Robot Rollouts}
\label{sec:app_rollouts}
\begin{figure}[htbp]
\centering
\setlength{\tabcolsep}{0pt}
\begin{tabular}{@{}c@{\hspace{3pt}}*{7}{c}@{}}
\rotatebox[origin=c]{90}{\small\textbf{T1} Loco-manip} & \raisebox{-0.5\height}{\includegraphics[width=0.132\linewidth]{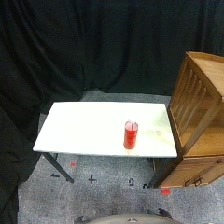}} & \raisebox{-0.5\height}{\includegraphics[width=0.132\linewidth]{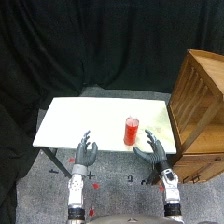}} & \raisebox{-0.5\height}{\includegraphics[width=0.132\linewidth]{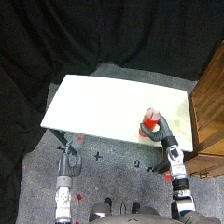}} & \raisebox{-0.5\height}{\includegraphics[width=0.132\linewidth]{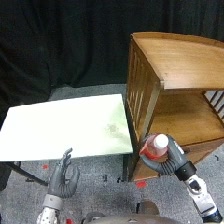}} & \raisebox{-0.5\height}{\includegraphics[width=0.132\linewidth]{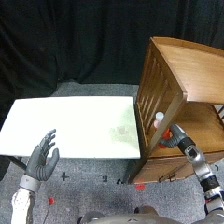}} & \raisebox{-0.5\height}{\includegraphics[width=0.132\linewidth]{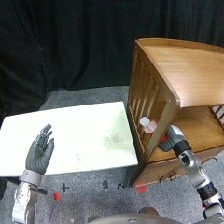}} & \raisebox{-0.5\height}{\includegraphics[width=0.132\linewidth]{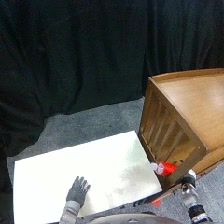}} \\[2pt]
\rotatebox[origin=c]{90}{\small\textbf{T2} Loco-motion} & \raisebox{-0.5\height}{\includegraphics[width=0.132\linewidth]{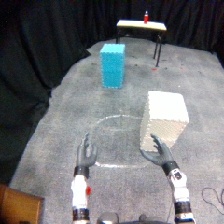}} & \raisebox{-0.5\height}{\includegraphics[width=0.132\linewidth]{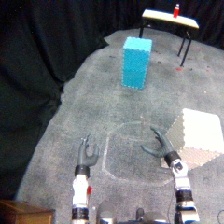}} & \raisebox{-0.5\height}{\includegraphics[width=0.132\linewidth]{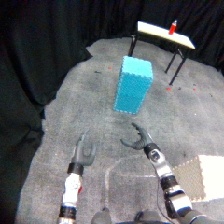}} & \raisebox{-0.5\height}{\includegraphics[width=0.132\linewidth]{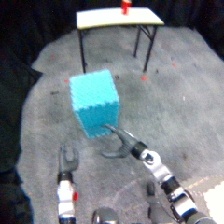}} & \raisebox{-0.5\height}{\includegraphics[width=0.132\linewidth]{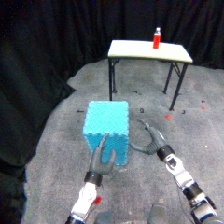}} & \raisebox{-0.5\height}{\includegraphics[width=0.132\linewidth]{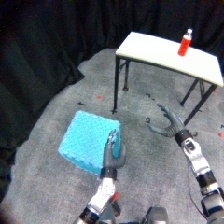}} & \raisebox{-0.5\height}{\includegraphics[width=0.132\linewidth]{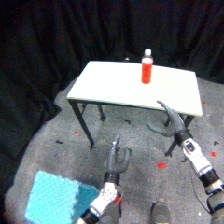}} \\[2pt]
\rotatebox[origin=c]{90}{\small\textbf{T3} Long-horizon} & \raisebox{-0.5\height}{\includegraphics[width=0.132\linewidth]{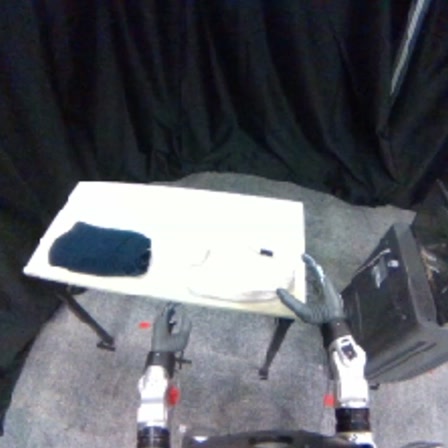}} & \raisebox{-0.5\height}{\includegraphics[width=0.132\linewidth]{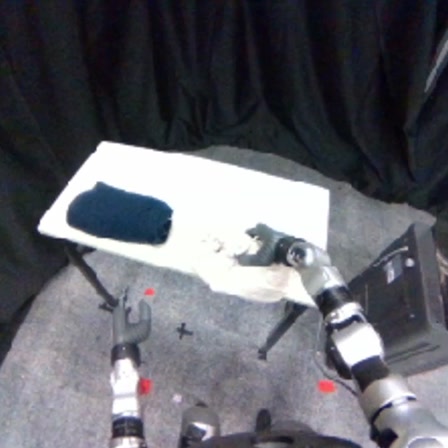}} & \raisebox{-0.5\height}{\includegraphics[width=0.132\linewidth]{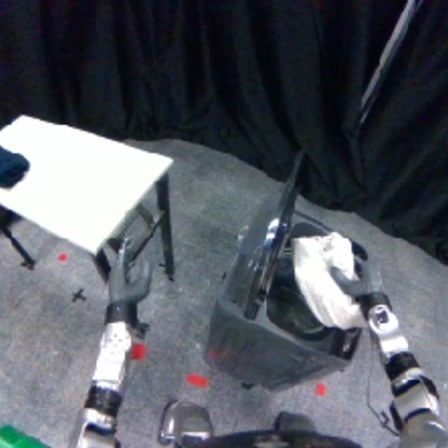}} & \raisebox{-0.5\height}{\includegraphics[width=0.132\linewidth]{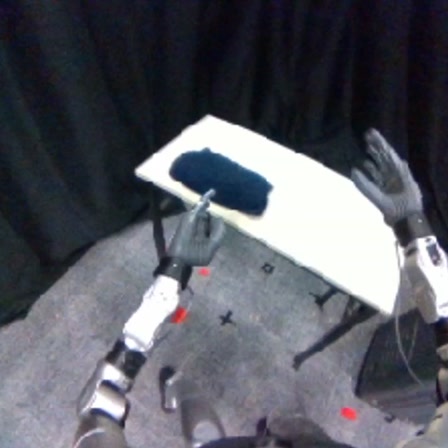}} & \raisebox{-0.5\height}{\includegraphics[width=0.132\linewidth]{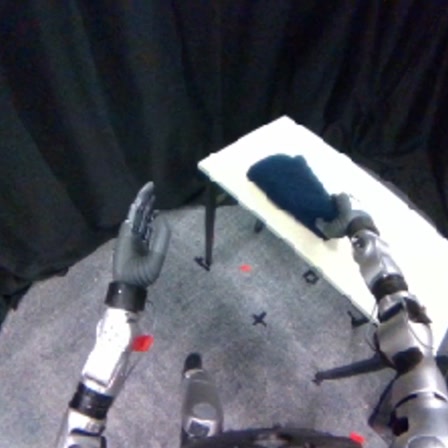}} & \raisebox{-0.5\height}{\includegraphics[width=0.132\linewidth]{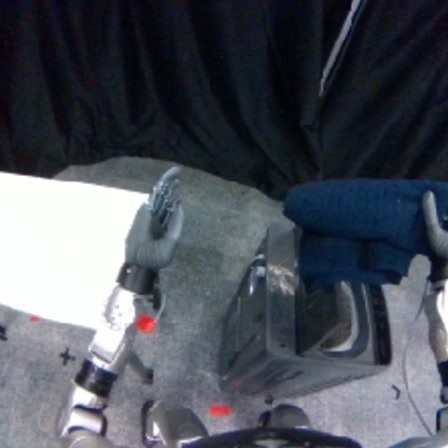}} & \raisebox{-0.5\height}{\includegraphics[width=0.132\linewidth]{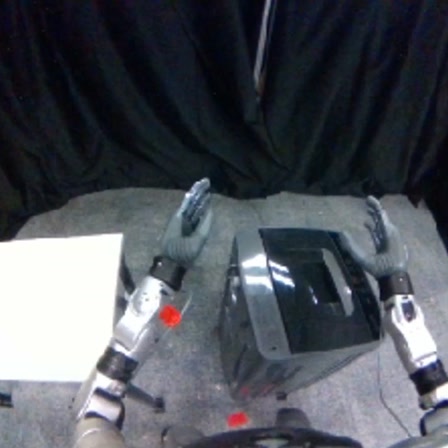}} \\
\end{tabular}
\caption{\textbf{Real-robot rollouts from the head camera.} Each row shows seven frames of one successful rollout, sampled at a fixed interval. T1: the robot walks to the table, grasps the bottle, turns, and places it on the shelf. T2: it approaches the red bottle on the table. T3: it puts both pieces of clothing into the washer.}
\label{fig:inference}
\end{figure}

Fig.~\ref{fig:inference} shows the head-camera view of successful real-robot rollouts on the three tasks.

\begingroup
\setlength{\parskip}{.55em}
\setlength{\intextsep}{9pt}
\renewcommand{\arraystretch}{1.0}
\section{Simulation Benchmark}
\label{sec:app_simple}
We evaluate transfer from \pretraindata on SIMPLE~[S3], a simulated Unitree G1 benchmark with its own action space and whole-body controllers. We use its six main tasks, official training demonstrations, and evaluator. Each task is evaluated on 10 episodes at each of three levels (180 episodes total). Level~0 adds random distractor objects; Level~1 also randomizes object materials and lighting; Level~2 further varies the initial positions of the target objects and the robot.

\paragraph{Setup.}
\emph{With pretraining}, we initialize one model per task from Stage~1. We replace the state encoder for SIMPLE's 32-dimensional state and rebuild the input and output layers for its 36-dimensional action: 32 upper-body targets relative to the current state and four navigation commands ($v_x$, $v_y$, $v_{\mathrm{yaw}}$, $q_{\mathrm{yaw}}$). We remove the spatial reconstruction head and copy all remaining weights. Each model trains for 40K steps with batch size 128 and learning rate $10^{-4}$, using one $192{\times}320$ camera view, 48-step action chunks, min/max action normalization, and color jitter. We add Gaussian state noise (standard deviation 0.05 in normalized units) to 30\% of samples. \emph{Without pretraining}, we initialize the same architecture from Wan2.2 as in Stage~1, train jointly on the six tasks for 40K steps, and fine-tune on each task for 10K steps. The action space, camera view, chunk length, and action normalization are the same in both recipes.

\begin{table}[htbp]
\centering
\small
\setlength{\tabcolsep}{6pt}
\caption{\textbf{SIMPLE with and without \pretraindata pretraining.} L0/L1/L2 gives successes out of 10 episodes per task and level. Success rates pool all three levels. The \emph{Total} row pools 60 episodes per level and 180 overall. Task names abbreviate the SIMPLE environments (\eg XMovePick: G1WholebodyXMovePickTeleop-v0).}
\label{tab:simple}
\begin{tabular}{@{}lcccc@{}}
\toprule
& \multicolumn{2}{c}{\textbf{Without pretraining}} & \multicolumn{2}{c}{\textbf{With pretraining}} \\
\cmidrule(lr){2-3}\cmidrule(l){4-5}
\textbf{Task} & L0/L1/L2 & Total (\%) & L0/L1/L2 & Total (\%) \\
\midrule
XMovePick & 10/10/3 & 76.7 & 10/10/8 & 93.3 \\
BendPick & 9/9/7 & 83.3 & 9/8/10 & 90.0 \\
Handover & 8/8/10 & 86.7 & 9/10/10 & 96.7 \\
BetweenTables & 0/7/3 & 33.3 & 5/3/7 & 50.0 \\
Tabletop & 9/10/5 & 80.0 & 10/8/6 & 80.0 \\
XMoveBendPick & 7/7/8 & 73.3 & 10/9/7 & 86.7 \\
\midrule
Total & 43/51/36 & 72.2 & 53/48/48 & 82.8 \\
\bottomrule
\end{tabular}
\end{table}

\paragraph{Results.}
Models initialized from Stage~1 succeed in 149 of 180 episodes (82.8\%), versus 130 (72.2\%) without \pretraindata pretraining (Tab.~\ref{tab:simple}). Success rates are higher on five tasks and unchanged on Tabletop. Success counts are higher at Level~0 (+10) and Level~2 (+12).

\section{Additional System Measurements}
\label{sec:app_exp}

\paragraph{System timing.}
On an A100, compiled 1V+2A sampling uses one video step and two action steps with cached video context. Relative to eager 10V+10A, it reduces median chunk latency from 829 to 75\,ms ($11\times$ speedup), with a mean action difference of 0.006 in normalized units. On the robot, the median time from exposure to chunk receipt is 146\,ms. The process-isolated TensorRT BFM publishes at 49.5\,Hz (p99 interval: 20.23\,ms), compared with 45.3\,Hz and gaps up to 48\,ms in the threaded loop (Tab.~\ref{tab:system}).

\begin{table}[htbp]
\centering
\small
\setlength{\tabcolsep}{6pt}
\caption{\textbf{System timing.} V/A: video/action denoising steps; pX: Xth percentile. Closed-loop rows are measured on the RTX~4090 workstation driving the physical G1; slash-separated values follow the row-label or group-heading order; p95 values are measured per row and are not additive.}
\label{tab:system}
\begin{tabular}{@{}lr@{}}
\toprule
\multicolumn{2}{@{}l}{\emph{Policy inference on one A100, p50}} \\
10V+10A eager vs.\ 1V+2A compiled & 829 / 75\,ms \\
\midrule
\multicolumn{2}{@{}l}{\emph{Closed-loop pipeline on the robot (RTX 4090), p50 / p95}} \\
Camera exposure to request dispatch & 30 / 49\,ms \\
Request to chunk receipt (incl.\ inference) & 116 / 131\,ms \\
\quad of which server inference & 96 / 102\,ms \\
Camera exposure to chunk receipt & 146 / 169\,ms \\
\midrule
\multicolumn{2}{@{}l}{\emph{BFM control loop on the robot}} \\
Publish rate, threaded vs.\ process-isolated & 45.3 / 49.5\,Hz \\
Per-tick compute duration, p50 / p99 & 8.1 / 11.7\,ms \\
Publish interval (process-isolated), p50 / p99 & 20.16 / 20.23\,ms \\
\bottomrule
\end{tabular}
\end{table}

\endgroup
\clearpage
\section{Annotation Prompts}
\label{sec:app_prompts}

The listings reproduce the prompts of our annotation code (Sec.~\ref{sec:app_annotation}). Text in angle brackets is filled in for each clip.

\begin{lstlisting}[caption={Annotation prompt. It follows the frames, each of which is preceded by the text \texttt{t=<time>s}. \texttt{<D>}: clip duration in seconds; \texttt{<N>}: number of frames; \texttt{<K>}: $\lfloor D/5\rfloor$, the largest number of 5\,s steps; \texttt{<CAMERA>}, \texttt{<REFERENCE>}, \texttt{<MOTION>}: Listings~\ref{lst:prompt_camera}--\ref{lst:prompt_motion}.},label={lst:prompt_main}]
You are labelling a first-person video clip for training a robot policy that follows language instructions.
The clip is <D> s long. Above are <N> frames from it in temporal order, each preceded by its time in seconds from the clip start.
<CAMERA> The wearer's own hands are drawn as grey, white or dark-blue hand models. They reach in from the bottom of the image, the left hand on the left side and the right hand on the right side; call them "the hands" and never mistake them or their parts (such as dark-blue fingers) for objects or tools. Other people may appear (faces blurred); their hands are not drawn as hand models, and what they do is never the wearer's action.

<REFERENCE>
<MOTION>
Write a JSON object with:
- "task": the goal of the whole clip as one short imperative instruction, e.g. "Hang the striped towel on the hook by the door." It names what the wearer spends most of the clip doing, not a brief action at its start or end. Name the goal only; leave out the scene, the background and the posture ("while sitting", "on a white background", "at a table with a green tablecloth").
- "subtasks": the sub-goals that make up the task, in temporal order, each with "start" and "end" in seconds. A sub-goal is one meaningful step a person could be asked to do on its own, e.g. "Walk to the dining table.", "Pick up the blue plate with the right hand.", "Put the plate into the sink.", "Open the top drawer of the dresser.", "Climb the stairs to the bedroom."

How to write the subtasks (all examples only show the format; describe this clip and never copy an example):
- Each sub-goal lasts at least 5 seconds, so this clip has room for at most <K>. Split where the goal changes (a new object, a new place, a new kind of action), not where the motion changes; reaching, grasping, holding and letting go belong to the sub-goal they serve. The steps cover the whole clip without gaps: the first starts at 0.0, each starts where the previous one ends, and the last ends at <D>.
- Write each sub-goal as one imperative sentence of about 6 to 12 words: the action, the object, and where it goes or the place the wearer walks to. Add the hand or how the body moves only when it matters ("with the left hand", "bend down and", "turn around and").
- If the clip holds a single sub-goal, it covers the whole task but says more concretely how it is done (which hand, from where, to where, how the body moves); never repeat the task word for word. For task "Get the remote." write "Walk to the TV stand and pick up the remote with the right hand."
- A sub-goal is not a list of movements. Bad: "Step backward, turn right, walk sideways and turn left while gesturing." Good: "Turn around and walk into the bathroom." Bad: "Slice the carrot, push the pieces off, then gather them and put them in the bowl." Good: "Slice the carrot on the cutting board." followed by "Put the carrot slices into the bowl."
- The hand notes from hand tracking say when each of the wearer's hands is in view, moving or still. While both are out of view, the wearer is not handling anything in the frames: hands and objects that move then belong to other people, so write those seconds from the wearer's body movement (or the narration), e.g. "Stand at the table facing the card players." When only one hand is in view, the hand you see is that one.
- When one hand only holds or steadies something while the other hand works, the step is about what the working hand does, e.g. "Hold the frame with the left hand and attach the yellow block with the right hand." Use the hand notes to tell which hand is working; never describe only the holding hand.
- Write only the wearer's own actions: what the drawn hands touch, hold or move, and where the wearer walks or turns. If another person shuffles cards, opens a door or hands something over, that is not a step for the wearer. When the wearer only stands, watches or talks, write the body position or movement, e.g. "Stand facing the pool table." or "Turn left toward the window."
- Treat the reference and the body motion summary as facts: the narration tells what happens, with which objects, and when; the summary tells where the wearer walks, turns, climbs or stops, and which hand is working. Do not turn the summary into steps. Follow the order of events in the frames.
- Name only objects you can see in the frames or that the narration names, specifically (colour, type). If you cannot tell what the hands hold, describe how it looks ("the small red box", "the fluffy red bundle") instead of guessing; never add a tool or object (knife, spatula, phone) that is not visible. Never use "object", "item", "thing", "something", "the destination", or vague verbs such as "interact with", "manipulate", "handle", "move the hands".
- No numbers. Natural English with articles. Never say "robot", "C", "the camera wearer" or "the user"; say "the hands", "the left hand", "the right hand".
- Before each instruction, fill "evidence": what the frames show at the start and at the end of that step, in a few words, e.g. "start: empty pan, hand holds the white bowl; end: batter covers the pan, bowl on the counter". Place each step where the frames show its change happening; the instruction must match the evidence.
- For each step set "basis": "seen" if the frames clearly show it, "reference" if it comes from the reference and the frames agree, "inferred" if it is a guess.
Answer with the JSON object only.
\end{lstlisting}

\begin{lstlisting}[caption={Camera line (\texttt{<CAMERA>}) for each source dataset.},label={lst:prompt_camera}]
egodex: The video is from a head-mounted camera looking at a tabletop or workspace.
nymeria: The video is from a head-mounted fisheye camera, so the image is circular and distorted; the wearer may be walking around a house.
\end{lstlisting}

\begin{lstlisting}[caption={Reference text (\texttt{<REFERENCE>}). The variant depends on the text available for the clip; the headings in this listing are not part of the prompt.},label={lst:prompt_reference}]
EgoDex (description of the whole recording):
Reference description of the whole recording this clip was cut from: "<recording description>"
The recording often has several stages (for example setting dominoes up and later toppling them, or building a figure and later taking it apart), and this clip may show only one of them. Use the reference to name the objects; decide from the frames which stage this clip shows. An action counts only when the frames show its result (something ends up in a new place or state). Never write a step, or a task, from the reference that you cannot see happening in these frames.

Nymeria with timed narration:
Human-written narration of this clip ("C" is the camera wearer), with times in seconds from the clip start, written while watching a higher-resolution view. It is the most reliable source for what happens, with which objects, and when:
  <a>-<b>s: <narration line>
  ...
Summary of the surrounding activity: "<activity summary>"
Narration lines may begin before or end after the clip; leave out what happens outside it.

Nymeria with activity summaries only:
Human-written summary of what the camera wearer ("C") does around this clip, written while watching a higher-resolution view. Each line covers about 30 s (times in seconds from the clip start, cut to the clip), so it may also describe actions and objects from before or after this clip:
  <a>-<b>s: <activity summary>
  ...
Human-written narration of the wearer's posture and arm and leg movements, about one line per 5 s:
  <a>-<b>s: <motion narration>
  ...
Use the summary to recognise the place, the objects and the people. Write only what the frames show the wearer doing in this clip, and when; name an object from the summary only if it appears in the frames.

No reference text:
No reference description is available; describe what the frames show. Name an object only when it is clearly recognisable in the frames; otherwise describe how it looks or describe only the movement.
\end{lstlisting}

\begin{lstlisting}[caption={Motion summary (\texttt{<MOTION>}) for one 16.6\,s Nymeria clip, computed from the 10\,Hz pelvis and palm poses.},label={lst:prompt_motion}]
Body motion (reliable for direction, turning and going up or down):
  0.0-2.0s: walking sideways to the left, going down (stairs or slope), turning right
  2.0-16.5s: turning slightly right in place
Wearer's hands (from hand tracking; a hand out of view is outside the frames, a still hand is resting or holding something):
  0.0-16.5s: both hands moving
\end{lstlisting}

\begin{lstlisting}[caption={Revision message, sent as a new user turn after the model's answer when a rule-based check flags it. The bracketed problem names are not part of the message. \texttt{<S>}: number of steps in the answer; \texttt{<step>}: the flagged step.},label={lst:prompt_repair}]
Your answer has a problem: <PROBLEMS>. Answer again for the same clip. Each step must be one goal, such as picking up, inserting, placing or opening something, or walking to a place. Fold reaching, releasing, adjusting, checking and holding into the neighbouring step. When the same cycle repeats or the same motion goes on, use one step for all of it, e.g. "Thread the beads onto the string one by one."

<PROBLEMS> joins the messages of the detected problems with "; ":
[short_step] every step must last at least 5 seconds; merge shorter steps into a neighbouring step (this clip allows at most <K> steps)
[many_steps] <S> steps is far too many
[filler_step] steps such as "<step>" are not separate actions
[hold_only] a step only holds or steadies something: say what the hands actually do with it (press, fold, tear, open, attach ...), or what the other hand does while one hand holds it
[step_repeats_task] the only step repeats the task word for word: keep it covering the whole task but say more concretely how it is done, e.g. which hand, from where, to where and how the body moves
[task_scene] the task describes the scene or posture: name the goal only, without "while sitting", the background or the tablecloth
[compound_step] a step is a list of movements: write one sub-goal per step and split separate goals into their own steps of at least 5 seconds (this clip allows up to <K>)
[compound_step, no room for more steps] a step is a list of movements: write the sub-goal those movements serve, as one short sentence with the action, the object and where it goes
[passive] describe only the wearer's own body movement (e.g. "Stand still facing the pool table.", "Turn left toward the window.") instead of watching, looking at, listening, talking, waiting or monitoring
[has_number] instructions must not contain numbers, distances or angles
[vague_object] name each object and place specifically instead of generic words such as "object", "item", "something" or "the destination"; if you cannot tell what an object is, describe how it looks, e.g. "the small red box"
[vague_action] replace vague verbs such as "interact with", "manipulate", "handle" or "move the hands" with the concrete action (pick up, press, stack, wave, point ...); if you cannot tell what the hands do, describe only how the body moves
[inferred_step] these steps are guesses: "<step>". Replace them with only what the frames show; describe how an unknown object looks instead of guessing what it is
[telegraphic] write the task and every step as natural English sentences with articles, e.g. "Walk from the kitchen to the living room." instead of "Walk from kitchen to living room."; keep the content unchanged
[too_long] instructions are too long: about 12 words for the task and for each step, keeping only the movement, the object and where it goes, in natural English with articles
\end{lstlisting}

\begin{lstlisting}[caption={Screening prompt, sent in a separate request after the same frames. Phrases in square brackets appear only for clips with human narration; without narration, \texttt{<NARRATION>} reads ``No human narration is available for this clip; judge from the frames only.''},label={lst:prompt_check}]
You are checking an annotation of a first-person video clip for errors. The clip is <D> s long. Above are <N> frames from it in temporal order, each preceded by its time in seconds from the clip start.
<CAMERA> The wearer's own hands are drawn as grey, white or dark-blue hand models reaching in from the bottom of the image (left hand on the left, right hand on the right); they are hands, not objects. Other people (faces blurred) have normal hands, and what they do is not the wearer's action.

<NARRATION>
<MOTION>
Annotation to check (written by someone else; it may be wrong):
  task: <task>
  [<start>-<end>s] <instruction>
  ...

Check the annotation against the frames[ and the narration]. Report only these serious errors, and only when the frames[ or the narration] clearly show it:
- hallucinated_object: the task or a step names an object or tool that is not in the frames[ nor in the narration], or a clearly different thing (a phone for a remote, a knife that is not there). A near-synonym is fine (mug for cup).
- wrong_action: the wearer does not do the stated action in this clip, does the opposite (put down instead of pick up, take apart instead of assemble, take out instead of put in), or the object is already in the stated end state at the start (already held, open, assembled, inside).
- other_person: an action done by another person is written as the wearer's.
- task_misses_main: the task names a brief or marginal action while most of the clip is clearly something else.
- timing_major: most of a step's action lies outside its time range, or the steps are in the wrong order.
Do not report small things: a boundary off by a second or two, a left-out detail, the wrong hand, a wrong colour, generic or short wording.
Most annotations are correct. Is there at least one of these serious errors that the frames clearly show? Answer with one word: ok or wrong.
\end{lstlisting}

\section*{Supplementary References}
{\small
\noindent Numbered citations [1]--[48] refer to the references of the main paper; the works below are cited only in this supplement.
\begin{list}{}{\setlength{\leftmargin}{2.2em}\setlength{\labelwidth}{1.8em}\setlength{\itemsep}{2pt}}
\item[{[S1]}] Ilya Loshchilov and Frank Hutter. Decoupled weight decay regularization. In \emph{International Conference on Learning Representations (ICLR)}, 2019.
\item[{[S2]}] Shangchen Zhou, Chongyi Li, Kelvin C.\,K. Chan, and Chen Change Loy. ProPainter: Improving propagation and transformer for video inpainting. In \emph{Proceedings of the IEEE/CVF International Conference on Computer Vision (ICCV)}, pages 10477--10486, 2023.
\item[{[S3]}] Songlin Wei, Zhenhao Ni, Jie Liu, Zhenyu Zhao, Junjie Ye, Hongyi Jing, Junkai Xia, Xiawei Liu, Michael Leong, Liang Heng, Di Huang, and Yue Wang. SIMPLE: Simulation-based policy learning and evaluation for humanoid loco-manipulation. \emph{arXiv preprint arXiv:2606.08278}, 2026.
\end{list}}

\end{document}